\documentclass[10pt,twocolumn,letterpaper]{article}
\usepackage[pagenumbers]{cvpr}
\usepackage{amsmath,amssymb}
\usepackage{graphicx,booktabs,multirow,array}
\definecolor{bestred}{HTML}{F8D0D0}
\definecolor{secondyellow}{HTML}{FFF0B3}
\newcommand{\best}[1]{\begingroup\setlength{\fboxsep}{0.6pt}\colorbox{bestred}{\textbf{#1}}\endgroup}
\newcommand{\second}[1]{\begingroup\setlength{\fboxsep}{0.6pt}\colorbox{secondyellow}{\underline{#1}}\endgroup}
\newcommand{\vect}[1]{\boldsymbol{#1}}
\definecolor{linkblue}{rgb}{0.21,0.49,0.74}
\usepackage[breaklinks,colorlinks,allcolors=linkblue]{hyperref}
\title{PriorGuard-GS: Continuous Prior Guidance for Sparse-View Reconstruction}
\author{%
  Bate Li\quad Houqiang Zhong\quad Tianchi Zhu\quad Zhengxue Cheng\quad Li Song\quad Wenjun Zhang\\[2pt]
  Shanghai Jiao Tong University\\[1pt]
  {\small\ttfamily\{\href{mailto:woxelikeloud@sjtu.edu.cn}{woxelikeloud},
  \href{mailto:zhonghouqiang@sjtu.edu.cn}{zhonghouqiang},
  \href{mailto:zhutianchi@sjtu.edu.cn}{zhutianchi},
  \href{mailto:zxcheng@sjtu.edu.cn}{zxcheng},
  \href{mailto:song_li@sjtu.edu.cn}{song\_li},
  \href{mailto:zhangwenjun@sjtu.edu.cn}{zhangwenjun}\}@sjtu.edu.cn}%
}
\hypersetup{
  pdfauthor={Bate Li, Houqiang Zhong, Tianchi Zhu, Zhengxue Cheng, Li Song, Wenjun Zhang},
  pdftitle={PriorGuard-GS: Continuous Prior Guidance for Sparse-View Reconstruction}
}

\makeatletter
\g@addto@macro\@maketitle{
\begin{minipage}{\textwidth}
\centering
\captionsetup{hypcap=false}
\includegraphics[width=\linewidth]{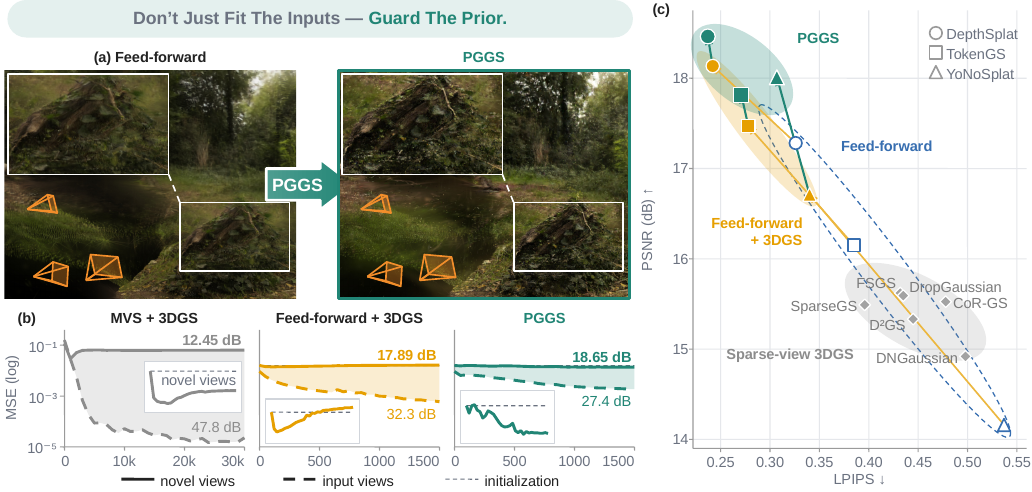}
\captionof{figure}{\textbf{Continuous prior guidance improves novel views.}
(a) DepthSplat prediction and PGGS on \emph{stump} from 6 inputs.
(b) MSE on 6 input and 5 novel views; thin dashed lines mark initialization, numbers are final PSNRs.
MVS + 3DGS runs 30k steps from multi-view stereo points.
Feed-forward + 3DGS (prediction as initialization) and PGGS run 1.5k steps from DepthSplat.
(c) 4-input means over 32 scenes (\cref{tab:separated_views}); lines connect each model; the gray group holds the 6 optimization-based sparse-view 3DGS methods.}
\label{fig:teaser}
\end{minipage}
}
\makeatother

\begin{document}
\raggedbottom
\maketitle

% 摘要
\begin{abstract}
Feed-forward Gaussian models reconstruct a 3D scene from a few photographs in one pass, but post-optimizing with sparse inputs leads to overfitting, because the learned prior is used only once at initialization.
We present PriorGuard-GS (PGGS), a plug-and-play post-processing module that keeps the pretrained prior in the loop throughout optimization and adapts it to a new scene without retraining.
Prior-Guided Geometry Adaptation updates the scene features with a shared geometry-focused low-rank transformation, and re-decodes them with the frozen pretrained decoder, so the prior shapes the geometry throughout optimization and the refined geometry remains an output of the pretrained decoder.
Prior-Conditioned Compensation attaches separate rendering Gaussians to the decoded prior primitives, corrects their local geometry, decouples appearance from the prior, and adapts the scene capacity, so scene-specific detail is no longer bound to the pretrained feature layout.
PGGS delivers large gains across different feed-forward models, improving PSNR over feed-forward prediction by up to 5.38\,dB. On a new split with widely separated inputs, it improves over direct optimization by up to 1.29\,dB, for every model and input view count, and exceeds the best of 6 optimization-based sparse-view 3DGS methods by up to 2.84\,dB.
It also attains the best SSIM and LPIPS on LLFF. In our experiments, PGGS plugs into 6 feed-forward models of different architectures and input types without retraining, including 2 for unposed inputs.
\end{abstract}

% 引言
\section{Introduction}
\label{sec:intro}

Sparse-view reconstruction with 3D Gaussian splatting (3DGS)~\cite{gaussians3d} reconstructs and renders a 3D scene from a few photographs in real time, enabling e-commerce and virtual reality applications~\cite{sparp,pragmatist}.
With so few views, the reconstruction overfits, generalizing poorly to novel viewpoints, especially when the inputs are widely separated as in real captures.

Optimization-based methods compensate with regularizers: DS-NeRF and RegNeRF supervise depth or unobserved viewpoints~\cite{dsnerf,regnerf}, FSGS and DNGaussian add depth priors~\cite{fsgs,dngaussian}, CoR-GS co-regularizes 2 fields~\cite{corgs}, and DropGaussian and D$^2$GS drop Gaussians during training~\cite{dropgaussian,ddgs}.
These regularizers work well when the views are close, but no regularizer supplies the geometry of a large unobserved region, so the reconstruction falls back on fitting the few inputs.
Feed-forward models adapt well to such view settings~\cite{depthsplat,tokengs}, since their priors keep geometry coherent between distant views, but these priors stay tied to the training distribution, so their predictions still need per-scene optimization.
Optimizing them directly (Feed-forward + 3DGS in \cref{fig:teaser}) consults the prior only once and overfits the inputs again.
The prior should guide the optimization trajectory, not only its starting point.

We therefore propose PriorGuard-GS (PGGS), a plug-and-play post-processing module that turns the prediction of any feed-forward model into a better scene-specific reconstruction without retraining the model.
PGGS consists of 2 modules: Prior-Guided Geometry Adaptation (PGA), which keeps geometric updates on the prior, and Prior-Conditioned Compensation (PCC), which adds scene-specific detail on top of the prior.
The former updates the scene features with a shared low-rank transformation and decodes them with the frozen pretrained decoder at every step, so the prior shapes the geometry throughout optimization and not only at initialization.
We observe that predicting appearance jointly with geometry lowers reconstruction quality (\cref{fig:observation,tab:attribute_ablation}), which we attribute to the stronger demands that a coupled prediction places on the feature distribution. PCC therefore attaches a variable set of rendering Gaussians to the decoded primitives, predicts their local geometric corrections with a shared compensation decoder, adapts their scene capacity to the scene, and optimizes appearance parameters per Gaussian.
Existing test-time adaptation methods refine the prediction, the latents, or the weights of a pretrained model, but they keep its decoded output as the final rendered representation. The most related of them, TokenGS~\cite{tokengs}, also refines scene tokens through a frozen decoder. PGGS instead retains the prior only as a geometric reference, leaving the rendering Gaussians free to correct geometry, fit appearance, and adapt capacity.

\begin{figure}[!t]
\centering
\includegraphics[width=\linewidth]{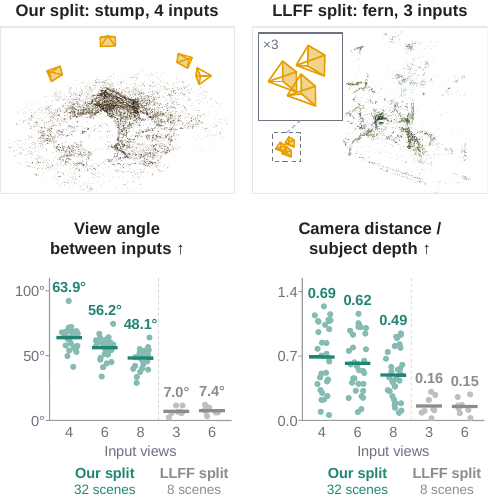}
\caption{\textbf{Input-view separation.}
Top: 4-input \emph{stump} and 3-input LLFF \emph{fern}.
Bottom: pairwise optical-axis angles and depth-normalized camera distances; dots/bars show scenes/means.
Subject depth is the median scene depth in each input's central $50\%\times50\%$ window.}
\label{fig:cameras}
\end{figure}

To evaluate this paradigm, we build a 32-scene split with widely separated inputs from the DL3DV test set~\cite{dl3dv}, Mip-NeRF 360~\cite{mipnerf360}, and Tanks and Temples~\cite{tanksandtemples}, with 4, 6, and 8 input views per scene; their optical axes differ by 48--64$^\circ$ on average, against 7$^\circ$ on LLFF (\cref{fig:cameras}).
Across 3 pretrained models, PGGS improves PSNR over feed-forward prediction by 1.18--5.38\,dB and over direct optimization by 0.20--1.29\,dB, and its strongest integration leads the best of 6 optimization-based sparse-view 3DGS methods by 1.06--2.84\,dB (\cref{tab:separated_views}).
On LLFF, PGGS attains the best PSNR with 3 inputs and the best SSIM and LPIPS with both input counts.
Overall, PGGS achieves better results across 6 feed-forward models without retraining, spanning pixel-aligned, token-based, and voxel-aligned prediction, with and without input poses.

Our contributions are as follows:

\begin{itemize}\setlength{\itemsep}{0pt}\setlength{\parskip}{0pt}
\item We propose PriorGuard-GS, a plug-and-play post-processing module that keeps the pretrained prior guiding scene optimization at every update.
\item We design a compensation module that adds scene-specific detail with capacity adaptation, keeping geometry conditioned on the prior while optimizing appearance per rendering Gaussian.
\item We build a 32-scene split with widely separated input views to complement narrow-baseline benchmarks, and integrate PGGS into 6 feed-forward models of different architectures and input types.
\end{itemize}

\begin{figure*}[tp]
\centering
\includegraphics[width=\linewidth]{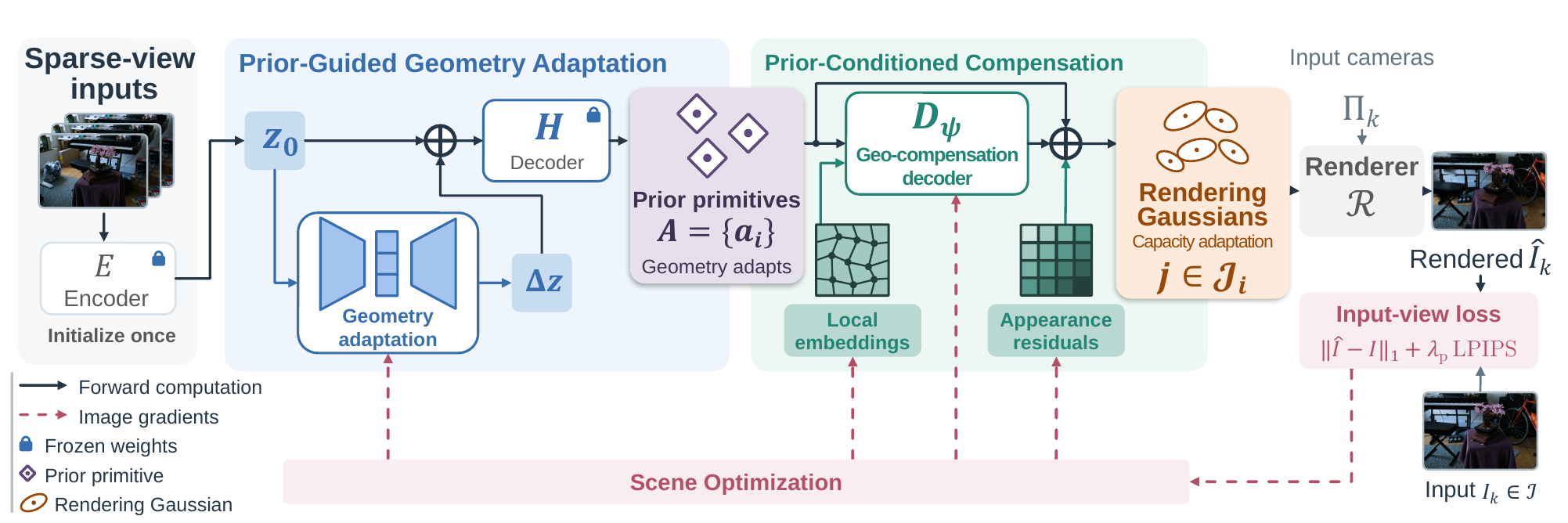}
\caption{\textbf{PGGS overview.}
A frozen pretrained decoder maps adapted features to prior primitives that condition local geometric corrections.
Rendering Gaussians compensate with local geometry, per-Gaussian appearance, and capacity adaptation.}
\label{fig:overview}
\end{figure*}

% 相关工作
\section{Related work}
\label{sec:related}

\paragraph{Sparse-view regularization.}
Sparse-view methods supplement image fitting with supervision or priors. NeRF-based reconstruction~\cite{mipnerf360} needs dense views, so sparse-view methods add supervision, as DS-NeRF, RegNeRF, and FreeNeRF~\cite{dsnerf,regnerf,freenerf} do with depths, unobserved viewpoints, and input frequencies.
Gaussian-based methods~\cite{gaussians3d} regulate the primitives instead, and those designed for very few inputs are closest to our setting. FSGS~\cite{fsgs} unpools Gaussians to recover coverage and guides them with monocular depth and augmented views, and DropGaussian~\cite{dropgaussian} removes Gaussians at random so that no small set dominates the fit; DNGaussian and SparseGS~\cite{dngaussian,sparsegs} add depth priors, CoR-GS~\cite{corgs} co-regularizes 2 fields, D$^2$GS~\cite{ddgs} guides dropout by depth and density, and diffusion-generated pseudo-views~\cite{gsgs} offer a generative route.
Apart from the generative route, these regularizers bridge small angular gaps between inputs and weaken when the inputs are widely separated.
A separate line of work organizes Gaussians around learned anchors and predicts their attributes from viewing direction and distance~\cite{scaffoldgs}, targeting rendering quality rather than sparse supervision.

\paragraph{Feed-forward Gaussian reconstruction.}
Feed-forward models predict Gaussians in one pass, and the two we adapt most often show how much their feature layouts differ: DepthSplat~\cite{depthsplat} combines pretrained monocular depth features with multi-view matching, whereas TokenGS~\cite{tokengs} predicts from learnable tokens whose count is independent of resolution and view number. The same interface covers pixel-aligned cost volumes (pixelSplat, MVSplat)~\cite{pixelsplat,mvsplat}, detected primitives (OffTheGrid)~\cite{offthegrid}, and voxel-aligned features (VolSplat)~\cite{volsplat}.
Camera requirements vary as much: pointmap-based reconstruction~\cite{dust3r_cvpr24,wang2025vggt} predicts dense geometry from unposed images, Splatt3R and FreeSplatter~\cite{splatt3r,freesplatter} reconstruct from uncalibrated images, NoPoSplat~\cite{noposplat} removes poses but keeps intrinsics, and AnySplat and YoNoSplat~\cite{anysplat,yonosplat} predict cameras together with the scene.
PGGS only requires a differentiable geometry decoder, so it applies to any of these models regardless of feature layout or camera requirement.

\paragraph{Test-time scene and model adaptation.}
Test-time adaptation refines a pretrained model or its prediction on the input images of a single scene. InstantSplat~\cite{instantsplat} refines Gaussians and cameras photometrically from a pretrained initialization, LoRA3D~\cite{lora3d} adapts a geometric foundation model with multi-view pseudo-labels, VoxelTTO~\cite{voxeltto} adapts lightweight model components under camera supervision, Diff3R~\cite{diff3r} learns an initialization and uncertainty-dependent update bounds through a differentiable Gaussian optimizer, and Difix3D+~\cite{difix3d} repairs rendered pseudo-views with diffusion.
Among these methods, TokenGS~\cite{tokengs} is the closest to ours: it also refines scene latents through a frozen decoder, but its decoded Gaussians remain the rendered representation, whereas PGGS keeps the prior as a geometric reference and lets a separate set of rendering Gaussians adapt geometry, appearance, and capacity, with pretrained weights fixed.

% 方法
\section{PriorGuard-GS}
\label{sec:method}

PGGS post-processes the prediction of a pretrained feed-forward model using only the inputs as supervision (\cref{fig:overview}).
Geometry stays conditioned on the prior: the frozen decoder supplies evolving geometric references, which a separate set of rendering Gaussians compensates with local geometric corrections, per-Gaussian appearance, and capacity adaptation.
\Cref{sec:repr} defines the 2 representations, \cref{sec:anchor} presents PGA, \cref{sec:child} presents PCC, and \cref{sec:optimization} describes the scene optimization.

\subsection{Representation}
\label{sec:repr}

For input images $\mathcal I=\{I_k\}_{k=1}^{K}$ with cameras $\{\Pi_k\}_{k=1}^{K}$, a pretrained encoder $E$ produces scene features $z_0$.
The decoder $H$ maps them to $N$ \emph{prior primitives}, $A=\{a_i\}_{i=1}^{N}$.
Each primitive contains geometry parameters $\vect\xi_i$ (position, scale, and rotation) and appearance parameters, namely initial spherical-harmonic coefficients $\mathbf c_i^0$ and an initial opacity logit $\ell_i^0$.
Adaptation keeps each model's native feature layout, updates geometry, and holds the initial appearance reference fixed.

A prior primitive serves as a reference for a variable set of \emph{rendering Gaussians}, indexed by $j\in\mathcal J_i$.
Each has a learnable local embedding $v_{ij}$, corrections to its geometry parameters, and its own appearance parameters.
The renderer $\mathcal R$ composites these Gaussians from their geometry and appearance parameters.
Only the rendering Gaussians are rasterized; prior indices and pretrained feature dimensions remain fixed as rendering Gaussians are added or removed.
At initialization, each prior primitive carries 1 rendering Gaussian with zero corrections, reproducing the feed-forward prediction exactly.

\begin{figure}[t]
\centering
\includegraphics[width=\linewidth]{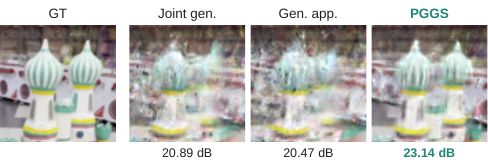}
\caption{\textbf{Per-Gaussian appearance optimization avoids artifacts.}
Selected DL3DV scene, 8 inputs, YoNoSplat (\cref{tab:attribute_ablation}).
Columns: \emph{GT} ground truth; \emph{Joint gen.} appearance predicted jointly with geometry; \emph{Gen. app.} generated appearance.}
\label{fig:observation}
\end{figure}

\begin{table*}[!tp]
\centering
\caption{\textbf{Separated-view reconstruction.}
Means over 32 scenes and all novel views (\cref{sec:setup}).
Best/second-best: \best{bold}/\second{underlined}.}
\label{tab:separated_views}
% ===== 表格正文：main32_body（开始） =====
\begingroup\small\setlength{\tabcolsep}{3pt}\renewcommand{\arraystretch}{0.98}
\begin{tabular*}{\linewidth}{@{\extracolsep{\fill}}lcccccccccc@{}}
\toprule
\multirow{2}{*}{Method} & \multirow{2}{*}{Condition} & \multicolumn{3}{c}{4 views} & \multicolumn{3}{c}{6 views} & \multicolumn{3}{c}{8 views} \\
\cmidrule(lr){3-5}\cmidrule(lr){6-8}\cmidrule(lr){9-11}
 &  & PSNR$\uparrow$ & SSIM$\uparrow$ & LPIPS$\downarrow$ & PSNR$\uparrow$ & SSIM$\uparrow$ & LPIPS$\downarrow$ & PSNR$\uparrow$ & SSIM$\uparrow$ & LPIPS$\downarrow$ \\
\midrule
FSGS & \multirow{6}{*}{\centering\shortstack{Sparse-view\\3DGS}} & 15.620 & 0.457 & 0.432 & 18.233 & 0.588 & 0.315 & 19.707 & 0.655 & 0.264 \\
CoR-GS &  & 15.524 & 0.468 & 0.478 & 17.867 & 0.588 & 0.329 & 19.312 & 0.653 & 0.266 \\
D$^2$GS &  & 15.331 & 0.445 & 0.445 & 17.702 & 0.569 & 0.337 & 19.145 & 0.642 & 0.274 \\
DropGaussian &  & 15.592 & 0.454 & 0.435 & 17.797 & 0.576 & 0.333 & 19.424 & 0.650 & 0.267 \\
DNGaussian &  & 14.918 & 0.418 & 0.498 & 17.066 & 0.536 & 0.379 & 18.688 & 0.615 & 0.309 \\
SparseGS &  & 15.490 & 0.428 & 0.396 & 17.398 & 0.542 & 0.304 & 18.852 & 0.615 & 0.246 \\
\midrule
DepthSplat & \multirow{3}{*}{\centering\shortstack{Feed-forward\\prediction}} & 17.282 & 0.574 & 0.326 & 17.713 & 0.601 & 0.307 & 18.327 & 0.623 & 0.290 \\
TokenGS &  & 16.149 & 0.502 & 0.385 & 16.951 & 0.535 & 0.367 & 17.286 & 0.551 & 0.352 \\
YoNoSplat &  & 14.160 & 0.376 & 0.537 & 14.245 & 0.382 & 0.519 & 14.447 & 0.388 & 0.509 \\
\midrule
TokenGS-50 steps & \multirow{2}{*}{\centering\shortstack{Test-time\\training}} & 16.710 & 0.488 & 0.410 & 18.138 & 0.542 & 0.370 & 18.672 & 0.561 & 0.351 \\
TokenGS-1500 steps & & 16.147 & 0.444 & 0.451 & 17.876 & 0.525 & 0.357 & 18.985 & 0.574 & 0.306 \\
\midrule
DepthSplat & \multirow{3}{*}{\centering\shortstack{Direct\\optimization}} & \second{18.135} & \second{0.585} & \second{0.242} & \second{19.578} & \second{0.645} & \second{0.205} & 20.562 & \second{0.684} & \second{0.181} \\
TokenGS &  & 17.470 & 0.554 & 0.278 & 19.079 & 0.620 & 0.231 & 20.215 & 0.655 & 0.200 \\
YoNoSplat &  & 16.714 & 0.451 & 0.340 & 17.816 & 0.508 & 0.296 & 18.721 & 0.547 & 0.259 \\
\midrule
DepthSplat & \multirow{3}{*}{PGGS} & \best{18.462} & \best{0.603} & \best{0.237} & \best{19.993} & \best{0.658} & \best{0.199} & \best{20.767} & \best{0.688} & \best{0.177} \\
TokenGS &  & 17.816 & 0.567 & 0.271 & 19.467 & 0.625 & 0.224 & \second{20.598} & 0.654 & 0.195 \\
YoNoSplat &  & 18.009 & 0.506 & 0.307 & 18.941 & 0.544 & 0.263 & 19.825 & 0.578 & 0.230 \\
\bottomrule
\end{tabular*}
\endgroup
% ===== 表格正文：main32_body（结束） =====
\end{table*}

\subsection{Prior-Guided Geometry Adaptation}
\label{sec:anchor}

PGA updates the frozen decoder's input with a shared low-rank transformation, factorized into 2 matrices~\cite{lora}:
\begin{equation}
    \Delta z=\bar z_0 W_{\downarrow}W_{\uparrow}.
    \label{eq:latent}
\end{equation}
Here $\bar z_0$ normalizes each feature vector by its root-mean-square magnitude and scales it by the global $\operatorname{RMS}(z_0)/\sqrt r$.
For feature width $d$, the factors $W_{\downarrow}\in\mathbb R^{d\times r}$ and $W_{\uparrow}\in\mathbb R^{r\times d}$ apply the same transformation of rank at most $r$ at every feature location.

The adapted features are decoded at every optimization step by $H^{\mathrm{geo}}$, the part of $H$ that outputs position, scale, and rotation:
\begin{equation}
    \vect\xi=H^{\mathrm{geo}}(z_0+\Delta z).
    \label{eq:anchor}
\end{equation}
Each $a_i$ combines this updated geometry with its fixed appearance reference $(\mathbf c_i^0,\ell_i^0)$.
Image gradients pass through $H^{\mathrm{geo}}$ to the geometry adaptation matrices, so decoded geometry changes while pretrained weights remain fixed.

\subsection{Prior-Conditioned Compensation}
\label{sec:child}

\paragraph{Geometry compensation.}
To add geometric detail at the scale of individual Gaussians, a shared \emph{geometry compensation decoder} $D_\psi$ predicts corrections from the prior primitive's attributes and a rendering Gaussian's local embedding:
\begin{equation}
    \delta\vect\xi_{ij}=D_\psi(a_i,v_{ij}).
    \label{eq:child_decoder}
\end{equation}
This scene-specific multilayer perceptron shares weights $\psi$, while local embeddings distinguish Gaussians associated with the same primitive.
The decoder's output layer and initial local embeddings are zero-initialized.
Rendering geometry is
\begin{equation}
    \vect\xi_{ij}=\vect\xi_i\oplus(\delta\vect\xi_{ij},b^{\mathrm{geo}}_{ij}).
    \label{eq:child_geometry}
\end{equation}
Here $\oplus$ adds position and log-scale corrections and composes incremental rotations; $b^{\mathrm{geo}}_{ij}$ records fixed splitting offsets.

\paragraph{Appearance compensation.}
Appearance is compensated without a decoder: when $D_\psi$ also generates the appearance parameters, towers in \cref{fig:observation} show ghosting and color bleeding, and all 3 metrics drop (\cref{tab:attribute_ablation}).
Each rendering Gaussian therefore learns independent spherical-harmonic and opacity-logit residuals:
\begin{equation}
    \mathbf c_{ij}=\mathbf c_i^0+\Delta\mathbf c_{ij}.
    \label{eq:color}
\end{equation}
\begin{equation}
    \ell_{ij}=\ell_i^0+\Delta\ell_{ij}+b^\alpha_{ij}.
    \label{eq:opacity}
\end{equation}
$\Delta\mathbf c_{ij}$ and $\Delta\ell_{ij}$ are learnable appearance residuals, and $b^\alpha_{ij}$ is a fixed opacity offset introduced by splitting.

\paragraph{Capacity adaptation.}
We allocate capacity by splitting Gaussians with large accumulated screen-position gradients and pruning sufficiently old, low-opacity Gaussians.
New Gaussians inherit the prior association and local parameters, with fixed offsets setting their birth geometry and appearance parameters; their embeddings and appearance then receive independent updates.
The \hyperref[sec:supp_split_rule]{supplement} specifies splitting and pruning.

Unlike Scaffold-GS~\cite{scaffoldgs}, which optimizes free anchors and generates all attributes of their local Gaussians, including appearance, PCC keeps its primitives as the output of a frozen decoder and predicts only their geometric corrections, with appearance optimized per Gaussian (\cref{tab:attribute_ablation}).

\begin{figure*}[!tp]
\centering
\includegraphics[width=\linewidth]{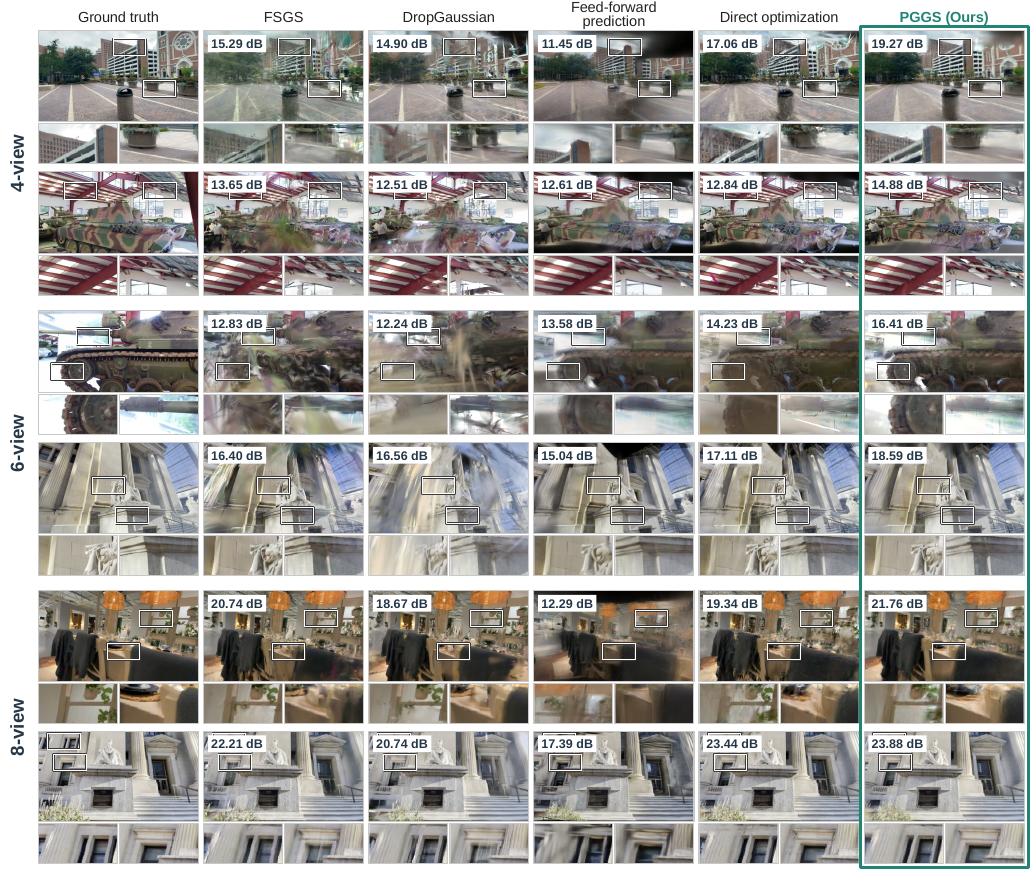}
\caption{\textbf{PGGS recovers finer detail.}
Two selected DL3DV/Tanks and Temples examples per input count, with pretrained models varying across rows.}
\label{fig:main_qualitative}
\end{figure*}

\begin{figure*}[!tp]
\centering
\includegraphics[width=\linewidth]{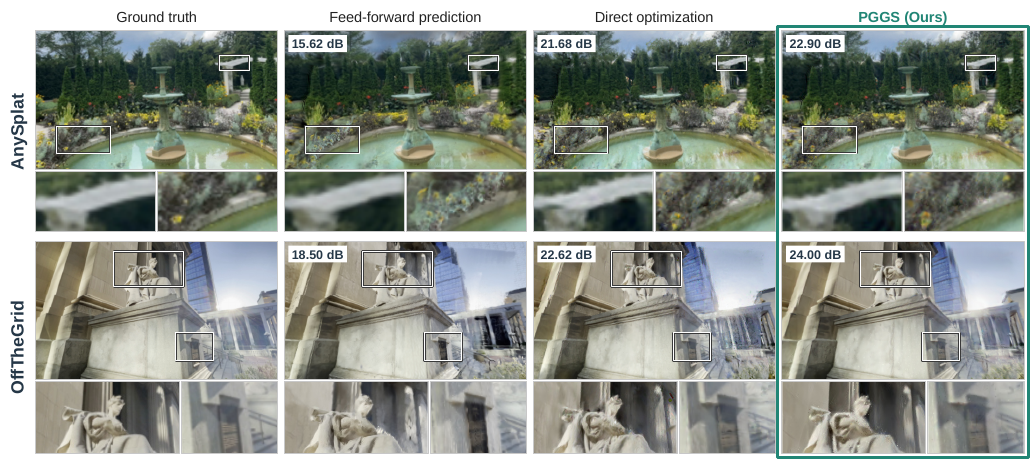}
\caption{\textbf{Unposed reconstruction on DL3DV.}
6 inputs, with a crop of AnySplat's $448\times448$ output and OffTheGrid at $518\times294$ for this scene.}
\label{fig:unposed_qualitative}
\end{figure*}

\begin{table}[!t]
\centering
\caption{\textbf{LLFF reconstruction.}
8 scenes on the LLFF split.
Best/second-best: \best{bold}/\second{underlined}.}
\label{tab:llff}
% ===== 表格正文：llff_body（开始） =====
\begingroup\small\setlength{\tabcolsep}{1.5pt}\renewcommand{\arraystretch}{0.98}
\begin{tabular*}{\linewidth}{@{\extracolsep{\fill}}lcccccc@{}}
\toprule
\multirow{2}{*}{Method} & \multicolumn{3}{c}{3 views} & \multicolumn{3}{c}{6 views} \\
\cmidrule(lr){2-4}\cmidrule(lr){5-7}
 & PSNR$\uparrow$ & SSIM$\uparrow$ & LPIPS$\downarrow$ & PSNR$\uparrow$ & SSIM$\uparrow$ & LPIPS$\downarrow$ \\
\midrule
\multicolumn{7}{l}{\emph{Sparse-view 3DGS}} \\
FSGS & 18.212 & 0.579 & 0.276 & \best{22.711} & 0.752 & 0.140 \\
CoR-GS & 17.669 & 0.568 & 0.283 & 22.161 & 0.732 & 0.169 \\
D$^2$GS & 17.747 & 0.562 & 0.266 & \second{22.697} & \second{0.754} & 0.133 \\
DropGaussian & 17.897 & 0.567 & 0.265 & 22.643 & 0.750 & 0.138 \\
DNGaussian & 17.164 & 0.534 & 0.318 & 21.261 & 0.701 & 0.185 \\
SparseGS & 14.082 & 0.406 & 0.375 & 17.926 & 0.616 & 0.235 \\
\midrule
\multicolumn{7}{l}{\emph{Feed-forward prediction}} \\
DepthSplat & 18.301 & 0.651 & 0.205 & 19.580 & 0.678 & 0.197 \\
VolSplat & 12.744 & 0.334 & 0.575 & 15.231 & 0.421 & 0.529 \\
YoNoSplat & 17.212 & 0.483 & 0.397 & 18.776 & 0.516 & 0.362 \\
\midrule
\multicolumn{7}{l}{\emph{Direct optimization}} \\
DepthSplat & 19.125 & \second{0.665} & \second{0.169} & 22.143 & 0.748 & \second{0.113} \\
VolSplat & 17.551 & 0.540 & 0.243 & 20.931 & 0.662 & 0.166 \\
YoNoSplat & 18.608 & 0.564 & 0.219 & 21.806 & 0.671 & 0.140 \\
\midrule
\multicolumn{7}{l}{\emph{PGGS}} \\
DepthSplat & \second{19.427} & \best{0.682} & \best{0.155} & 22.615 & \best{0.760} & \best{0.102} \\
VolSplat & 18.703 & 0.587 & 0.216 & 21.815 & 0.695 & 0.144 \\
YoNoSplat & \best{19.437} & 0.592 & 0.194 & 21.984 & 0.674 & 0.131 \\
\bottomrule
\end{tabular*}
\endgroup
% ===== 表格正文：llff_body（结束） =====
\end{table}

\subsection{Scene optimization}
\label{sec:optimization}

At each step, we sample an input image $I$, decode the current geometry, and render $\widehat I$ from its camera.
The geometry adaptation matrices, geometry compensation decoder, local embeddings, and appearance parameters are jointly optimized with
\begin{equation}
    \mathcal L=\|\widehat I-I\|_1+\lambda_{\mathrm p}\operatorname{LPIPS}(\widehat I,I).
    \label{eq:loss}
\end{equation}
The terms are mean absolute pixel error and learned perceptual image patch similarity (LPIPS)~\cite{lpips}, weighted by $\lambda_{\mathrm p}$.
Only input images supervise scene optimization; the pretrained encoder and decoder weights remain fixed.

To keep prior geometry usable on its own and discourage reliance on per-Gaussian corrections, we randomly mask the learned geometric correction branch for individual rendering Gaussians during training.
For inputs without known poses, the pretrained model initializes the input cameras and we also refine their extrinsics.
After optimization, we decode the final Gaussian representation for novel-view rendering.
The result is a standard set of 3D Gaussians, so rendering a novel view requires neither the pretrained model nor the compensation decoder.
The same procedure applies to every feed-forward model.

% 实验
\section{Experiments}
\label{sec:exp}

\subsection{Experimental setup}
\label{sec:setup}

\paragraph{Data and metrics.}
Our separated-view split contains 15 DL3DV~\cite{dl3dv}, 9 Mip-NeRF 360~\cite{mipnerf360}, and 8 Tanks and Temples~\cite{tanksandtemples} scenes.
Nested sets of 4, 6, and 8 inputs are selected for spatial coverage, with verified keypoint matches checking connectivity and novel-view support.
For this split, 4, 6, and 8 inputs have 3, 5, and 7 novel views, respectively.
Novel views exclude the union of the nested input sets and are shared across methods.
We also evaluate 8 LLFF~\cite{llff} scenes on the split of optimization-based methods~\cite{regnerf,fsgs}, with every eighth image as a novel view and 3 or 6 evenly sampled inputs.
We report full-image peak signal-to-noise ratio (PSNR), structural similarity (SSIM)~\cite{ssim}, and LPIPS~\cite{lpips} with AlexNet features.
Metrics are averaged over novel views within each scene, then equally over scenes.
The \hyperref[sec:supp_setup]{supplement} details the data splits, camera-separation definitions, and per-dataset results.

\paragraph{Comparisons.}
We compare 6 optimization-based sparse-view 3DGS methods using released implementations and objectives, with initialization and offline priors derived from the selected inputs (\cref{tab:separated_views}).
We use DepthSplat~\cite{depthsplat}, TokenGS~\cite{tokengs}, and YoNoSplat~\cite{yonosplat} on the separated-view split, DepthSplat, VolSplat~\cite{volsplat}, and YoNoSplat on LLFF, and AnySplat~\cite{anysplat} and OffTheGrid~\cite{offthegrid} for unposed inputs.
For each pretrained model, we compare feed-forward prediction, direct optimization, and PGGS from the same initialization.
Direct optimization and PGGS share the update budget and loss in \cref{eq:loss} with $\lambda_{\mathrm p}=0.2$; direct optimization retains density control.
We evaluate TokenGS test-time training with its official settings, at its official 50 steps and at 1,500 steps, matching the update budget of PGGS.

\begin{table*}[!tp]
\centering
\caption{\textbf{Unposed reconstruction.}
15 DL3DV scenes at native resolutions, evaluated with the protocol of AnySplat~\cite{anysplat}.
Best/second-best within each model: \best{bold}/\second{underlined}.}
\label{tab:unposed}
% ===== 表格正文：unposed_body（开始） =====
\begingroup\small\setlength{\tabcolsep}{3pt}\renewcommand{\arraystretch}{0.98}
\begin{tabular*}{\linewidth}{@{\extracolsep{\fill}}lcccccccccc@{}}
\toprule
\multirow{2}{*}{Model} & \multirow{2}{*}{Condition} & \multicolumn{3}{c}{4 views} & \multicolumn{3}{c}{6 views} & \multicolumn{3}{c}{8 views} \\
\cmidrule(lr){3-5}\cmidrule(lr){6-8}\cmidrule(lr){9-11}
 &  & PSNR$\uparrow$ & SSIM$\uparrow$ & LPIPS$\downarrow$ & PSNR$\uparrow$ & SSIM$\uparrow$ & LPIPS$\downarrow$ & PSNR$\uparrow$ & SSIM$\uparrow$ & LPIPS$\downarrow$ \\
\midrule
\multirow{3}{*}{AnySplat} & Feed-forward prediction & 15.972 & 0.540 & 0.299 & 17.213 & 0.591 & 0.265 & 18.108 & 0.622 & 0.243 \\
 & \shortstack{Direct optimization} & \second{17.081} & \second{0.550} & \second{0.282} & \second{18.711} & \second{0.604} & \second{0.245} & \second{19.634} & \second{0.638} & \second{0.219} \\
 & PGGS & \best{17.376} & \best{0.583} & \best{0.257} & \best{18.924} & \best{0.633} & \best{0.223} & \best{19.959} & \best{0.663} & \best{0.193} \\
\midrule
\multirow{3}{*}{OffTheGrid} & Feed-forward prediction & 15.813 & 0.484 & 0.345 & 18.031 & 0.591 & 0.266 & 18.649 & 0.620 & 0.252 \\
 & \shortstack{Direct optimization} & \second{17.300} & \second{0.583} & \second{0.254} & \second{19.920} & \second{0.674} & \second{0.189} & \second{20.627} & \best{0.687} & \second{0.185} \\
 & PGGS & \best{18.668} & \best{0.597} & \best{0.245} & \best{20.669} & \best{0.677} & \best{0.178} & \best{20.969} & \second{0.684} & \best{0.178} \\
\bottomrule
\end{tabular*}
\endgroup
% ===== 表格正文：unposed_body（结束） =====
\end{table*}

\begin{table*}[!tp]
\centering
\caption{\textbf{Geometry and capacity ablation.}
Means over 15 DL3DV scenes, then equally over the 3 pretrained models.
The last row is PGGS.
Best/second-best: \best{bold}/\second{underlined}.}
\label{tab:ablation}
% ===== 表格正文：module_body（开始） =====
\begingroup\small\setlength{\tabcolsep}{2pt}\renewcommand{\arraystretch}{0.98}
\begin{tabular*}{\linewidth}{@{\extracolsep{\fill}}cccccccccccc@{}}
\toprule
Frozen & Local & Capacity & \multicolumn{3}{c}{4 views} & \multicolumn{3}{c}{6 views} & \multicolumn{3}{c}{8 views} \\
\cmidrule(lr){4-6}\cmidrule(lr){7-9}\cmidrule(lr){10-12}
decoding & compensation & adaptation & PSNR$\uparrow$ & SSIM$\uparrow$ & LPIPS$\downarrow$ & PSNR$\uparrow$ & SSIM$\uparrow$ & LPIPS$\downarrow$ & PSNR$\uparrow$ & SSIM$\uparrow$ & LPIPS$\downarrow$ \\
\midrule
-- & -- & -- & 18.063 & 0.5756 & 0.2495 & 19.536 & 0.6326 & 0.2154 & 20.307 & 0.6586 & 0.1975 \\
$\checkmark$ & -- & -- & 18.431 & 0.5839 & 0.2291 & 19.851 & 0.6349 & 0.1926 & 20.455 & 0.6552 & 0.1786 \\
-- & $\checkmark$ & -- & 18.273 & 0.5877 & 0.2352 & 19.740 & 0.6429 & 0.1995 & 20.418 & 0.6640 & 0.1847 \\
-- & $\checkmark$ & $\checkmark$ & 18.366 & 0.5916 & 0.2334 & 19.916 & 0.6488 & 0.1965 & 20.583 & 0.6693 & 0.1824 \\
$\checkmark$ & $\checkmark$ & -- & \second{18.654} & \second{0.6013} & \second{0.2189} & \second{20.231} & \second{0.6621} & \second{0.1798} & \second{20.954} & \second{0.6879} & \second{0.1614} \\
\midrule
$\checkmark$ & $\checkmark$ & $\checkmark$ & \best{18.794} & \best{0.6090} & \best{0.2152} & \best{20.364} & \best{0.6680} & \best{0.1764} & \best{21.108} & \best{0.6936} & \best{0.1593} \\
\bottomrule
\end{tabular*}
\endgroup
% ===== 表格正文：module_body（结束） =====
\end{table*}

\begin{table*}[!tp]
\centering
\caption{\textbf{Geometry and appearance ablation.}
Rows: joint generation, generated appearance, and PGGS (per-Gaussian appearance).
Means over 15 DL3DV scenes and the 3 pretrained models. All variants use capacity adaptation.
Best/second-best: \best{bold}/\second{underlined}.}
\label{tab:attribute_ablation}
% ===== 表格正文：attribute_body（开始） =====
\begingroup\small\setlength{\tabcolsep}{2pt}\renewcommand{\arraystretch}{0.98}
\begin{tabular*}{\linewidth}{@{\extracolsep{\fill}}ccccccccccc@{}}
\toprule
\multirow{2}{*}{Prior outputs} & \multirow{2}{*}{$D_\psi$ outputs} & \multicolumn{3}{c}{4 views} & \multicolumn{3}{c}{6 views} & \multicolumn{3}{c}{8 views} \\
\cmidrule(lr){3-5}\cmidrule(lr){6-8}\cmidrule(lr){9-11}
 &  & PSNR$\uparrow$ & SSIM$\uparrow$ & LPIPS$\downarrow$ & PSNR$\uparrow$ & SSIM$\uparrow$ & LPIPS$\downarrow$ & PSNR$\uparrow$ & SSIM$\uparrow$ & LPIPS$\downarrow$ \\
\midrule
Geo.+App. & Geo.+App. & \second{18.617} & \second{0.5880} & 0.2455 & 20.058 & 0.6456 & 0.2033 & \second{20.843} & \second{0.6764} & 0.1766 \\
Geo. & Geo.+App. & 18.539 & 0.5877 & \second{0.2429} & \second{20.147} & \second{0.6513} & \second{0.1947} & 20.835 & 0.6763 & \second{0.1759} \\
\midrule
Geo. & Geo. & \best{18.794} & \best{0.6090} & \best{0.2152} & \best{20.364} & \best{0.6680} & \best{0.1764} & \best{21.108} & \best{0.6936} & \best{0.1593} \\
\bottomrule
\end{tabular*}
\endgroup
% ===== 表格正文：attribute_body（结束） =====
\end{table*}

\paragraph{Implementation.}
PGGS optimizes with Adam~\cite{adam} for 1,500 updates per scene.
The geometry compensation decoder has 2 hidden layers of width 64, and each rendering Gaussian carries a 16-dimensional local embedding.
Known-camera experiments keep the dataset poses, and all conditions within a model share training and evaluation resolution, with aspect-preserving images capped at an 800-pixel long edge and black backgrounds.
The \hyperref[sec:supp_config]{supplement} gives learning rates, per-model instantiations of $z_0$ and $H^{\mathrm{geo}}$, and the full configurations.

\subsection{Reconstruction from separated views}
\label{sec:separated_views}

\Cref{tab:separated_views} reports novel-view PSNR, SSIM, and LPIPS over the 32 scenes at 4, 6, and 8 inputs, with the 3 conditions per model sharing initialization.
PGGS on DepthSplat attains the best PSNR, SSIM, and LPIPS of all compared methods at every input count.
PGGS raises PSNR over direct optimization in all 9 model and input-count combinations by 0.20--1.29\,dB, and lowers LPIPS in all 9.
The gain is largest where the prior is weakest: on YoNoSplat (14.16\,dB with 4 inputs), it exceeds 1.1\,dB at every input count.

All 3 integrations also exceed the 6 optimization-based sparse-view 3DGS methods in PSNR and LPIPS at every input count; the strongest of those reaches 15.62\,dB with 4 inputs, below the DepthSplat and TokenGS predictions before any optimization.
PGGS with TokenGS exceeds TokenGS's official 50-step test-time training by 1.11--1.93\,dB.
At the same 1,500-update budget, PGGS improves PSNR over TokenGS test-time training by 1.59--1.67\,dB.
Compared with 50 steps, test-time training with 1,500 steps still partly overfits: with 4 inputs, PSNR drops from 16.71 to 16.15\,dB and LPIPS rises from 0.410 to 0.451, whereas PGGS reaches 17.82\,dB and 0.271 at the same budget.
This indicates that the gain of PGGS does not come from latent refinement alone.

\Cref{fig:main_qualitative} shows matched crops at each input count.
PGGS recovers noticeably sharper fine detail, resolving thin structures, textured facades, and small objects that remain blurred or merged in the other conditions, and it keeps those structures complete rather than fragmenting them, so edges stay continuous.
The advantage holds across all 3 input counts and is most evident at 4 inputs.

\subsection{Conventional sparse-view benchmark}
\label{sec:llff}

On the forward-facing LLFF split, PGGS improves all 3 metrics over direct optimization for every model at both input counts (\cref{tab:llff}).
The voxel-aligned VolSplat gains most, 1.15\,dB with 3 inputs and 0.88\,dB with 6; PGGS attains the best PSNR with 3 inputs on YoNoSplat (19.44\,dB) and the best SSIM and LPIPS at both counts on DepthSplat.

Although this split comes from the optimization-based methods, with 3 inputs all 3 PGGS integrations exceed every such method on all 3 metrics, leading the strongest by 1.2\,dB in PSNR and lowering the best LPIPS from 0.265 to 0.155.
With 6 inputs, PGGS on DepthSplat lowers their best LPIPS from 0.133 to 0.102.
Continuous prior guidance therefore remains beneficial even when closely spaced inputs already constrain most of the scene.

\subsection{Plug-in to unposed models}
\label{sec:unposed}

PGGS plugs into AnySplat and OffTheGrid without modifying their architectures or weights: joint scene and input-pose refinement starts from their predicted cameras on the 15 DL3DV scenes, and with the scene fixed, we follow the evaluation protocol of AnySplat~\cite{anysplat} and, for every condition, optimize the novel-view camera poses for 100 steps with their RGB images.
\Cref{tab:unposed} shows PSNR gains over direct optimization of 0.21--1.37\,dB across the two models, gains of 1.40--2.86\,dB over prediction, and lower LPIPS at every input count.

This setting exposes a failure mode absent from the posed experiments: one photometric error drives the scene and the camera-pose refinement together, so direct optimization can satisfy the inputs by bending both instead of explaining the pixels.
In \cref{fig:unposed_qualitative}, that appears as sheared or doubled edges rather than as blur, while PGGS, which references the prior geometry and corrects locally, keeps silhouettes single.

\subsection{Ablations}
\label{sec:ablation}

\paragraph{Geometry and rendering capacity.}
\label{sec:module_ablation}
\Cref{tab:ablation} varies how prior geometry is used while every row keeps per-Gaussian appearance; every entry averages 15 DL3DV scenes per model and then the 3 models equally.
Against the matched row that optimizes prior geometry directly and also has compensation and capacity adaptation, decoding through the frozen decoder adds 0.43--0.53\,dB.

Without capacity adaptation, compensation improves PSNR under both geometry pathways, by 0.11--0.21\,dB with directly optimized geometry and by 0.22--0.50\,dB with the frozen decoder.
Capacity adaptation adds a further 0.13--0.15\,dB with better SSIM and LPIPS, so the reference supplies the extent while compensation and capacity adaptation supply the detail.
The full model is the best on all 3 metrics at every input count.

\paragraph{Geometry and appearance pathways.}
\label{sec:attribute_ablation}
\Cref{tab:attribute_ablation} holds the geometry pathway fixed and varies how appearance is produced.
Per-Gaussian appearance gives the best results on all 3 metrics; against generated appearance, which predicts residuals with $D_\psi$, it gains 0.22--0.27\,dB and reduces LPIPS from 0.243/0.195/0.176 to 0.215/0.176/0.159 with 4/6/8 inputs.
Jointly generating appearance with geometry is close in PSNR but worst in LPIPS, so the decoder's error is spatially correlated with its geometric prediction.

In \cref{fig:observation}, predicted appearance produces streaks and color bleeding between adjacent Gaussians, because one shared decoder varies its residuals with the local embedding and not with the rendered image; per-Gaussian parameters carry no such shared bias and render the same regions smoothly.

% 结论
\noindent\begin{minipage}{\columnwidth}
\section{Conclusion}
\label{sec:conclusion}

PriorGuard-GS keeps a feed-forward prior guiding scene optimization: geometry is updated through the frozen decoder, while rendering Gaussians compensate for its limits in geometry, appearance, and capacity.
As a plug-and-play module that attaches to feed-forward models without retraining, it improves widely separated, forward-facing, and unposed reconstruction across 6 feed-forward models.
On a 32-scene split with widely separated inputs, it improves PSNR over feed-forward prediction by up to 5.38\,dB and over direct optimization for every model and input count.
Our ablations show that prior-guided geometry, per-Gaussian appearance, and capacity adaptation each contribute to this improvement.
We hope that keeping the prior in the loop offers a general recipe for refining feed-forward reconstructions as these models continue to improve.
\end{minipage}

{\small
\bibliographystyle{ieeenat_fullname}
\bibliography{main}

@Article{gaussians3d,
      author       = {Kerbl, Bernhard and Kopanas, Georgios and Leimk{\"u}hler, Thomas and Drettakis, George},
      title        = {{3D} {G}aussian Splatting for Real-Time Radiance Field Rendering},
      journal      = {ACM Transactions on Graphics},
      number       = {4},
      volume       = {42},
      month        = {July},
      year         = {2023},
      url          = {https://repo-sam.inria.fr/fungraph/3d-gaussian-splatting/}
}

@inproceedings{scaffoldgs,
  title={{Scaffold-GS}: Structured {3D} {G}aussians for view-adaptive rendering},
  author={Lu, Tao and Yu, Mulin and Xu, Linning and Xiangli, Yuanbo and Wang, Limin and Lin, Dahua and Dai, Bo},
  booktitle={Proceedings of the IEEE/CVF Conference on Computer Vision and Pattern Recognition},
  pages={20654--20664},
  year={2024}
}

@inproceedings{adam,
  author       = {Diederik P. Kingma and
                  Jimmy Ba},
  editor       = {Yoshua Bengio and
                  Yann LeCun},
  title        = {Adam: {A} Method for Stochastic Optimization},
  booktitle    = {3rd International Conference on Learning Representations, {ICLR} 2015,
                  San Diego, CA, USA, May 7-9, 2015, Conference Track Proceedings},
  year         = {2015},
  url          = {https://doi.org/10.48550/arXiv.1412.6980},
  doi          = {10.48550/ARXIV.1412.6980},
  bibsource    = {dblp computer science bibliography, https://dblp.org}
}

@article{ssim, title={Image quality assessment: from error visibility to structural similarity}, volume={13}, ISSN={1941-0042}, url={http://dx.doi.org/10.1109/TIP.2003.819861}, DOI={10.1109/tip.2003.819861}, number={4}, journal={IEEE Transactions on Image Processing}, publisher={Institute of Electrical and Electronics Engineers (IEEE)}, author={Zhou Wang and Bovik, A.C. and Sheikh, H.R. and Simoncelli, E.P.}, year={2004}, month=Apr, pages={600–612} }

@inproceedings{lpips,
  title={The Unreasonable Effectiveness of Deep Features as a Perceptual Metric},
  author={Zhang, Richard and Isola, Phillip and Efros, Alexei A and Shechtman, Eli and Wang, Oliver},
  booktitle={CVPR},
  year={2018}
}

@article{gsplat,
  author = {Ye, Vickie and Li, Ruilong and Kerr, Justin and Turkulainen, Matias and Yi, Brent and Pan, Zhuoyang and Seiskari, Otto and Ye, Jianbo and Hu, Jeffrey and Tancik, Matthew and Kanazawa, Angjoo},
  title = {{gsplat}: An Open-Source Library for {G}aussian Splatting},
  journal = {Journal of Machine Learning Research},
  volume = {26},
  number = {34},
  pages = {1--17},
  year = {2025}
}

@article{mipnerf360,
    title={{Mip-{NeRF} 360}: Unbounded Anti-Aliased Neural Radiance Fields},
    author={Jonathan T. Barron and Ben Mildenhall and 
            Dor Verbin and Pratul P. Srinivasan and Peter Hedman},
    journal={CVPR},
    year={2022}
}

@article{tanksandtemples,
    author    = {Arno Knapitsch and Jaesik Park and Qian-Yi Zhou and Vladlen Koltun},
    title     = {{Tanks and Temples}: Benchmarking Large-Scale Scene Reconstruction},
    journal   = {ACM Transactions on Graphics},
    volume    = {36},
    number    = {4},
    year      = {2017},
}

@inproceedings{dl3dv,
  title={{DL3DV-10K}: A large-scale scene dataset for deep learning-based {3D} vision},
  author={Ling, Lu and Sheng, Yichen and Tu, Zhi and Zhao, Wentian and Xin, Cheng and Wan, Kun and Yu, Lantao and Guo, Qianyu and Yu, Zixun and Lu, Yawen and others},
  booktitle={Proceedings of the IEEE/CVF Conference on Computer Vision and Pattern Recognition},
  pages={22160--22169},
  year={2024}
}

@InProceedings{fsgs,
author="Zhu, Zehao
and Fan, Zhiwen
and Jiang, Yifan
and Wang, Zhangyang",
editor="Leonardis, Ale{\v{s}}
and Ricci, Elisa
and Roth, Stefan
and Russakovsky, Olga
and Sattler, Torsten
and Varol, G{\"u}l",
title="{FSGS}: Real-Time Few-Shot View Synthesis Using {G}aussian Splatting",
booktitle="Computer Vision -- ECCV 2024",
year="2025",
publisher="Springer Nature Switzerland",
address="Cham",
pages="145--163",
isbn="978-3-031-72933-1"
}

@InProceedings{dngaussian,
    author    = {Li, Jiahe and Zhang, Jiawei and Bai, Xiao and Zheng, Jin and Ning, Xin and Zhou, Jun and Gu, Lin},
    title     = {{DNGaussian}: Optimizing Sparse-View {3D} {G}aussian Radiance Fields with Global-Local Depth Normalization},
    booktitle = {Proceedings of the IEEE/CVF Conference on Computer Vision and Pattern Recognition (CVPR)},
    month     = {June},
    year      = {2024},
    pages     = {20775-20785}
}

@InProceedings{corgs,
author="Zhang, Jiawei
and Li, Jiahe
and Yu, Xiaohan
and Huang, Lei
and Gu, Lin
and Zheng, Jin
and Bai, Xiao",
editor="Leonardis, Ale{\v{s}}
and Ricci, Elisa
and Roth, Stefan
and Russakovsky, Olga
and Sattler, Torsten
and Varol, G{\"u}l",
title="{CoR-GS}: Sparse-View {3D} {G}aussian Splatting via Co-regularization",
booktitle="Computer Vision -- ECCV 2024",
year="2025",
publisher="Springer Nature Switzerland",
address="Cham",
pages="335--352",
isbn="978-3-031-73232-4"
}

@InProceedings{dropgaussian,
    author    = {Park, Hyunwoo and Ryu, Gun and Kim, Wonjun},
    title     = {{DropGaussian}: Structural Regularization for Sparse-view {G}aussian Splatting},
    booktitle = {Proceedings of the IEEE/CVF Conference on Computer Vision and Pattern Recognition (CVPR)},
    month     = {June},
    year      = {2025},
    pages     = {21600-21609}
}

@inproceedings{ddgs,
title={{D$^2$GS}: Depth-and-Density Guided {G}aussian Splatting for Stable and Accurate Sparse-View Reconstruction},
author={Meixi Song and Xin Lin and Dizhe Zhang and Haodong Li and Xiangtai Li and Bo Du and Lu Qi},
booktitle={The Fourteenth International Conference on Learning Representations},
year={2026},
url={https://openreview.net/forum?id=7yvz93kBw9}
}

@inproceedings{sparsegs,
title={{SparseGS}: Sparse View Synthesis using {3D} {G}aussian Splatting},
author={Haolin Xiong and Sairisheek Muttukuru and Hanyuan Xiao and Rishi Upadhyay and Pradyumna Chari and Yajie Zhao and Achuta Kadambi},
booktitle={International Conference on 3D Vision 2025},
year={2025},
url={https://openreview.net/forum?id=O9GMl5UJbe}
}

@inproceedings{depthsplat,
      title   = {{DepthSplat}: Connecting {G}aussian Splatting and Depth},
      author  = {Xu, Haofei and Peng, Songyou and Wang, Fangjinhua and Blum, Hermann and Barath, Daniel and Geiger, Andreas and Pollefeys, Marc},
      booktitle={CVPR},
      year={2025}
    }

@InProceedings{tokengs,
    author    = {Ren, Jiawei and Tyszkiewicz, Michal Jan and Huang, Jiahui and Gojcic, Zan},
    title     = {{TokenGS}: Decoupling {3D} {G}aussian Prediction from Pixels with Learnable Tokens},
    booktitle = {Proceedings of the IEEE/CVF Conference on Computer Vision and Pattern Recognition (CVPR)},
    month     = {June},
    year      = {2026},
    pages     = {15365-15375}
}

@inproceedings{yonosplat,
  title     = {{YoNoSplat}: You Only Need One Model for Feedforward {3D} {G}aussian Splatting},
  author    = {Ye, Botao and Chen, Boqi and Xu, Haofei and Barath, Daniel and Pollefeys, Marc},
  booktitle = {International Conference on Learning Representations (ICLR)},
  year      = {2026}
}

@article{anysplat,
  title={{AnySplat}: Feed-forward {3D} {G}aussian splatting from unconstrained views},
  author={Jiang, Lihan and Mao, Yucheng and Xu, Linning and Lu, Tao and Ren, Kerui and Jin, Yichen and Xu, Xudong and Yu, Mulin and Pang, Jiangmiao and Zhao, Feng and others},
  journal={ACM Transactions on Graphics (TOG)},
  volume={44},
  number={6},
  pages={1--16},
  year={2025},
  publisher={ACM New York, NY, USA}
}

@inproceedings{offthegrid,
  title={{Off the Grid}: Detection of primitives for feed-forward {3D} {G}aussian splatting},
  author={Moreau, Arthur and Shaw, Richard and Nazarczuk, Michal and Shin, Jisu and Tanay, Thomas and Zhang, Zhensong and Xu, Songcen and P{\'e}rez-Pellitero, Eduardo},
  booktitle={Proceedings of the IEEE/CVF Conference on Computer Vision and Pattern Recognition},
  pages={11756--11766},
  year={2026}
}

@InProceedings{volsplat,
author="Wang, Weijie
and Chen, Yeqing
and Zhang, Zeyu
and Liu, Hengyu
and Wang, Haoxiao
and Feng, Zhiyuan
and Qin, Wenkang
and Chen, Feng
and Bian, Jia-Wang
and Zhu, Zheng
and Chen, Donny Y.
and Zhuang, Bohan",
editor="Favaro, Paolo
and Kukelova, Zuzana
and Maki, Atsuto
and Rohrbach, Anna
and Schindler, Konrad
and Tombari, Federico",
title="{VolSplat}: Rethinking Feed-Forward {3D} {G}aussian Splatting with Voxel-Aligned Prediction",
booktitle="Computer Vision -- ECCV 2026",
year="2026",
publisher="Springer Nature Switzerland",
address="Cham",
pages="1--19",
isbn="978-3-032-37232-1"
}

@inproceedings{lora,
title={Lo{RA}: Low-Rank Adaptation of Large Language Models},
author={Edward J Hu and Yelong Shen and Phillip Wallis and Zeyuan Allen-Zhu and Yuanzhi Li and Shean Wang and Lu Wang and Weizhu Chen},
booktitle={International Conference on Learning Representations},
year={2022},
url={https://openreview.net/forum?id=nZeVKeeFYf9}
}

@article{llff,
  title={Local Light Field Fusion: Practical View Synthesis with Prescriptive Sampling Guidelines},
  author={Ben Mildenhall and Pratul P. Srinivasan and Rodrigo Ortiz-Cayon and Nima Khademi Kalantari and Ravi Ramamoorthi and Ren Ng and Abhishek Kar},
  journal={ACM Transactions on Graphics (TOG)},
  year={2019}
}

@inproceedings{noposplat,
title={No Pose, No Problem: Surprisingly Simple {3D} {G}aussian Splats from Sparse Unposed Images},
author={Botao Ye and Sifei Liu and Haofei Xu and Xueting Li and Marc Pollefeys and Ming-Hsuan Yang and Songyou Peng},
booktitle={The Thirteenth International Conference on Learning Representations},
year={2025},
url={https://openreview.net/forum?id=P4o9akekdf}
}

@inproceedings{difix3d,
  title={{DIFIX3D+}: Improving {3D} Reconstructions with Single-Step Diffusion Models},
  author={Wu, Jay Zhangjie and Zhang, Yuxuan and Turki, Haithem and Ren, Xuanchi and Gao, Jun and Shou, Mike Zheng and Fidler, Sanja and Gojcic, Zan and Ling, Huan},
  booktitle={Proceedings of the Computer Vision and Pattern Recognition Conference},
  pages={26024--26035},
  year={2025}
}

@inproceedings{pixelsplat,
      title={{pixelSplat}: {3D} {G}aussian Splats from Image Pairs for Scalable Generalizable {3D} Reconstruction},
      author={David Charatan and Sizhe Li and Andrea Tagliasacchi and Vincent Sitzmann},
      year={2024},
      booktitle={CVPR},
}

@InProceedings{mvsplat,
author="Chen, Yuedong
and Xu, Haofei
and Zheng, Chuanxia
and Zhuang, Bohan
and Pollefeys, Marc
and Geiger, Andreas
and Cham, Tat-Jen
and Cai, Jianfei",
editor="Leonardis, Ale{\v{s}}
and Ricci, Elisa
and Roth, Stefan
and Russakovsky, Olga
and Sattler, Torsten
and Varol, G{\"u}l",
title="{MVSplat}: Efficient {3D} {G}aussian Splatting from Sparse Multi-view Images",
booktitle="Computer Vision -- ECCV 2024",
year="2025",
publisher="Springer Nature Switzerland",
address="Cham",
pages="370--386",
isbn="978-3-031-72664-4"
}

@InProceedings{freesplatter,
    author    = {Xu, Jiale and Gao, Shenghua and Shan, Ying},
    title     = {{FreeSplatter}: Pose-free {G}aussian Splatting for Sparse-view {3D} Reconstruction},
    booktitle = {Proceedings of the IEEE/CVF International Conference on Computer Vision (ICCV)},
    month     = {October},
    year      = {2025},
    pages     = {25442-25452}
}

@misc{diff3r,
      title={{Diff3R}: Feed-forward {3D} {G}aussian Splatting with Uncertainty-aware Differentiable Optimization},
      author={Yueh-Cheng Liu and Jozef Hladký and Matthias Nießner and Angela Dai},
      year={2026},
      eprint={2604.01030},
      archivePrefix={arXiv},
      primaryClass={cs.CV},
      url={https://arxiv.org/abs/2604.01030},
      howpublished={\emph{arXiv preprint arXiv:2604.01030}},
}

@misc{voxeltto,
      title={{VoxelTTO}: Voxel-Aligned Feed-Forward {3D} {G}aussian Splatting with Test-Time Optimization},
      author={Yibin Zhao and Yihan Pan and Yangwen Li and Jun Nan and Jianjun Yi},
      year={2026},
      eprint={2609.21498},
      archivePrefix={arXiv},
      primaryClass={cs.CV},
      url={https://arxiv.org/abs/2609.21498},
      howpublished={\emph{arXiv preprint arXiv:2609.21498}},
}

@inproceedings{lora3d,
title={{LoRA3D}: Low-Rank Self-Calibration of {3D} Geometric Foundation models},
author={Ziqi Lu and Heng Yang and Danfei Xu and Boyi Li and Boris Ivanovic and Marco Pavone and Yue Wang},
booktitle={The Thirteenth International Conference on Learning Representations},
year={2025},
url={https://openreview.net/forum?id=LSp4KBhAom}
}

@misc{instantsplat,
        title={{InstantSplat}: Sparse-view {G}aussian Splatting in Seconds},
        author={Zhiwen Fan and Kairun Wen and Wenyan Cong and Kevin Wang and Jian Zhang and Xinghao Ding and Danfei Xu and Boris Ivanovic and Marco Pavone and Georgios Pavlakos and Zhangyang Wang and Yue Wang},
        year={2024},
        eprint={2403.20309},
        archivePrefix={arXiv},
        primaryClass={cs.CV},
        howpublished={\emph{arXiv preprint arXiv:2403.20309}},
}

@misc{splatt3r,
      title={{Splatt3R}: Zero-shot {G}aussian Splatting from Uncalibrated Image Pairs},
      author={Brandon Smart and Chuanxia Zheng and Iro Laina and Victor Adrian Prisacariu},
      year={2024},
      eprint={2408.13912},
      archivePrefix={arXiv},
      primaryClass={cs.CV},
      url={https://arxiv.org/abs/2408.13912},
      howpublished={\emph{arXiv preprint arXiv:2408.13912}},
}

@InProceedings{dsnerf,
    author    = {Deng, Kangle and Liu, Andrew and Zhu, Jun-Yan and Ramanan, Deva},
    title     = {Depth-Supervised {NeRF}: Fewer Views and Faster Training for Free},
    booktitle = {Proceedings of the IEEE/CVF Conference on Computer Vision and Pattern Recognition (CVPR)},
    month     = {June},
    year      = {2022},
    pages     = {12882-12891}
}

@InProceedings{regnerf,
          author    = {Michael Niemeyer and Jonathan T. Barron and Ben Mildenhall and Mehdi S. M. Sajjadi and Andreas Geiger and Noha Radwan},  
          title     = {{RegNeRF}: Regularizing Neural Radiance Fields for View Synthesis from Sparse Inputs},
          booktitle = {Proc. IEEE Conf. on Computer Vision and Pattern Recognition (CVPR)},
          year      = {2022},
        }

@InProceedings{freenerf,
    author    = {Yang, Jiawei and Pavone, Marco and Wang, Yue},
    title     = {{FreeNeRF}: Improving Few-Shot Neural Rendering With Free Frequency Regularization},
    booktitle = {Proceedings of the IEEE/CVF Conference on Computer Vision and Pattern Recognition (CVPR)},
    month     = {June},
    year      = {2023},
    pages     = {8254-8263}
}

@InProceedings{gsgs,
    author    = {Kong, Hanyang and Yang, Xingyi and Wang, Xinchao},
    title     = {Generative Sparse-View {G}aussian Splatting},
    booktitle = {Proceedings of the IEEE/CVF Conference on Computer Vision and Pattern Recognition (CVPR)},
    month     = {June},
    year      = {2025},
    pages     = {26745-26755}
}

@inproceedings{sparp,
  title={{SpaRP}: Fast {3D} Object Reconstruction and Pose Estimation from Sparse Views},
  author={Xu, Chao and Li, Ang and Chen, Linghao and Liu, Yulin and Shi, Ruoxi and Su, Hao and Liu, Minghua},
  booktitle={European Conference on Computer Vision (ECCV)},
  year={2024}
}

@inproceedings{pragmatist,
  title={Pragmatist: Multiview Conditional Diffusion Models for High-Fidelity {3D} Reconstruction from Unposed Sparse Views},
  author={Zhang, Songchun and Zhao, Chunhui},
  booktitle={AAAI Conference on Artificial Intelligence (AAAI)},
  year={2025}
}

@InProceedings{dust3r_cvpr24,
    author    = {Wang, Shuzhe and Leroy, Vincent and Cabon, Yohann and Chidlovskii, Boris and Revaud, Jerome},
    title     = {{DUSt3R}: Geometric {3D} Vision Made Easy},
    booktitle = {Proceedings of the IEEE/CVF Conference on Computer Vision and Pattern Recognition (CVPR)},
    month     = {June},
    year      = {2024},
    pages     = {20697-20709}
}

@InProceedings{wang2025vggt,
    author    = {Wang, Jianyuan and Chen, Minghao and Karaev, Nikita and Vedaldi, Andrea and Rupprecht, Christian and Novotny, David},
    title     = {{VGGT}: Visual Geometry Grounded Transformer},
    booktitle = {Proceedings of the IEEE/CVF Conference on Computer Vision and Pattern Recognition (CVPR)},
    month     = {June},
    year      = {2025},
    pages     = {5294-5306}
}
}

% ================== Supplementary Material ==================
\clearpage
% Tighter spacing around floats and captions, so that the E-section figures and Tab. S9 share one page.
\setlength{\dblfloatsep}{8pt plus 2pt minus 2pt}
\setlength{\dbltextfloatsep}{10pt plus 2pt minus 2pt}
\setlength{\abovecaptionskip}{4pt}
\setlength{\belowcaptionskip}{0pt}

% ---- Supplementary numbering: Sec. A, Tab. S1, Fig. S1, Eq. (S1) ----
\appendix
\setcounter{table}{0}
\setcounter{figure}{0}
\setcounter{equation}{0}
% Keep hyperlink destinations distinct from those of the main paper.
\renewcommand{\theHtable}{supp.\arabic{table}}
\renewcommand{\theHfigure}{supp.\arabic{figure}}
\renewcommand{\theHequation}{supp.\arabic{equation}}
\renewcommand{\thetable}{S\arabic{table}}
\renewcommand{\thefigure}{S\arabic{figure}}
\renewcommand{\theequation}{S\arabic{equation}}

% Header shared by the result tables (same layout as Tab. 1 of the main paper).
\newcommand{\resulttable}[1]{%
\begingroup\small\setlength{\tabcolsep}{3pt}\renewcommand{\arraystretch}{0.98}
\begin{tabular*}{\linewidth}{@{\extracolsep{\fill}}lcccccccccc@{}}
\toprule
\multirow{2}{*}{Method} & \multirow{2}{*}{Condition} & \multicolumn{3}{c}{4 views} & \multicolumn{3}{c}{6 views} & \multicolumn{3}{c}{8 views} \\
\cmidrule(lr){3-5}\cmidrule(lr){6-8}\cmidrule(lr){9-11}
 &  & PSNR$\uparrow$ & SSIM$\uparrow$ & LPIPS$\downarrow$ & PSNR$\uparrow$ & SSIM$\uparrow$ & LPIPS$\downarrow$ & PSNR$\uparrow$ & SSIM$\uparrow$ & LPIPS$\downarrow$ \\
\midrule
#1
\bottomrule
\end{tabular*}
\endgroup}

\maketitlesupplementary
\pdfbookmark[0]{Supplementary Material}{supplement}

This supplement gives the method details referred to in the main paper (\cref{sec:supp_method}), the experimental setup (\cref{sec:supp_setup}), additional quantitative results (\cref{sec:supp_quant}) and qualitative results on LLFF (\cref{sec:supp_qual}), and a discussion of how PGGS and direct optimization change a scene during optimization, including a comparison at matched GPU time (\cref{sec:supp_discussion}).
Equation, table, figure, and section numbers without the prefix ``S'' or a letter refer to the main paper.

% =====================================================================
\section{Method details}
\label{sec:supp_method}

\subsection{Rendering Gaussian parameters}
\label{sec:supp_compose}

\paragraph{Geometry compensation decoder.}
The input of $D_\psi$ in Eq.~\eqref{eq:child_decoder} concatenates the attributes of the prior primitive $a_i$ with the local embedding $v_{ij}\in\mathbb R^{16}$: the position $\mathbf p_i$, the log-scale $\mathbf s_i$, the unit rotation quaternion $\mathbf q_i$, the opacity logit $\ell_i^0$, and the spherical-harmonic coefficients $\mathbf c_i^0$.
A layer normalization is followed by 2 hidden layers of width 64 with GELU activations and a linear output layer.
The output is the geometric correction $\delta\vect\xi_{ij}=(\delta\mathbf p_{ij},\delta\mathbf s_{ij},\delta\mathbf r_{ij})\in\mathbb R^{9}$.
Because the output layer and the local embeddings start at zero, all corrections are zero at initialization.
The decoder receives the current prior geometry, so its loss gradients also reach the geometry adaptation matrices through $H^{\mathrm{geo}}$.

\paragraph{Composition.}
The operator $\oplus$ in Eq.~\eqref{eq:child_geometry} composes position, log-scale, and rotation as
\begin{equation}
\begin{aligned}
    \mathbf p_{ij}&=\mathbf p_i+\delta\mathbf p_{ij}+\mathbf b^{\mathbf p}_{ij},\\
    \mathbf s_{ij}&=\mathbf s_i+\delta\mathbf s_{ij}+\mathbf b^{\mathbf s}_{ij},\\
    \mathbf q_{ij}&=\operatorname{normalize}\bigl(\mathbf q_i\otimes\exp(\delta\mathbf r_{ij})\bigr),
\end{aligned}
\label{eq:supp_compose}
\end{equation}
where $\exp(\cdot)$ maps an axis-angle vector to a unit quaternion and $\otimes$ is the quaternion product.
The splitting offsets $b^{\mathrm{geo}}_{ij}=(\mathbf b^{\mathbf p}_{ij},\mathbf b^{\mathbf s}_{ij})$ and $b^\alpha_{ij}$ in Eq.~\eqref{eq:opacity} are set when a Gaussian is split (\cref{sec:supp_split_rule}) and are zero otherwise.
Appearance follows Eqs.~\eqref{eq:color}--\eqref{eq:opacity}, with $\mathbf c_i^0$ and $\ell_i^0$ taken from the feed-forward prediction and held fixed.

\subsection{Splitting}
\label{sec:supp_split_rule}

Splitting takes place every 50 updates from update 100 to update 1,200.
Between 2 splitting events, each rendering Gaussian $g$ accumulates the norm of the loss gradient with respect to its projected 2D center, measured in pixels, over the updates in which it is visible in the sampled input:
\begin{equation}
    \sigma_g=\frac1{|\mathcal V_g|}\sum_{t\in\mathcal V_g}\Bigl\|\tfrac{W}{2}\,\partial_{u}\mathcal L_t,\;\tfrac{H}{2}\,\partial_{v}\mathcal L_t\Bigr\|_2,
    \label{eq:supp_score}
\end{equation}
where $(u,v)$ is the projected center in normalized image coordinates and $W\times H$ is the image size.
A prior primitive scores the maximum of $\sigma_g$ over its rendering Gaussians and is eligible when this score reaches the threshold $\tau$ (\cref{tab:supp_config}) and it has fewer than 6 rendering Gaussians.
At each event, the eligible primitives are ranked by score, at most $15\%$ of the number of prior primitives are selected, and each selected primitive splits its highest-scoring rendering Gaussian.

Let $\boldsymbol\mu$ be the position of the Gaussian to split, $\sigma_{\max}$ its largest scale, and $\mathbf e$ the corresponding principal axis in world coordinates.
The Gaussian moves to $\boldsymbol\mu-0.5\,\sigma_{\max}\mathbf e$ and a new Gaussian is added at $\boldsymbol\mu+0.5\,\sigma_{\max}\mathbf e$; both scales are divided by $1.6$, and the opacity of the new Gaussian is capped at $0.01$.
These changes are stored in the fixed offsets $b^{\mathrm{geo}}_{ij}$ and $b^\alpha_{ij}$, so the decoder's corrections continue from the split geometry.
The new Gaussian belongs to the same prior primitive and copies the local embedding and the appearance residuals of the split Gaussian; afterwards both are updated independently.

\subsection{Pruning}
\label{sec:supp_prune_rule}

Pruning takes place every 50 updates from update 100 to update 1,350, after splitting when both fall on the same update.
A rendering Gaussian is removed when its opacity is below $0.005$; Gaussians created by splitting are protected for their first 100 updates.

\subsection{Pretrained models}
\label{sec:supp_models}

\Cref{tab:supp_models} lists, for each pretrained model, the scene features $z_0$ that PGA adapts and the frozen modules that form $H^{\mathrm{geo}}$.
In every case $z_0$ is the last feature map before the layers that output Gaussian geometry, so $H^{\mathrm{geo}}$ consists of the model's own geometry layers with their pretrained weights.
Opacity and spherical harmonics are taken once from the feed-forward prediction as the appearance reference.
All models use their official weights.
For DepthSplat, we use the checkpoint trained on DL3DV at $256\times448$ for the separated-view split and the checkpoint trained at $448\times768$ for LLFF; for TokenGS, the 4-view checkpoint for 4 inputs and the 6-view checkpoint for 6 and 8 inputs.

\begin{table*}[t]
\centering
\caption{\textbf{Instantiations of $z_0$ and $H^{\mathrm{geo}}$.}
$d$: feature width.}
\label{tab:supp_models}
\begingroup\footnotesize\setlength{\tabcolsep}{4pt}\renewcommand{\arraystretch}{1.05}
\begin{tabular*}{\linewidth}{@{\extracolsep{\fill}}l>{\raggedright\arraybackslash}p{0.30\linewidth}c>{\raggedright\arraybackslash}p{0.40\linewidth}@{}}
\toprule
Model & Scene features $z_0$ & $d$ & Frozen geometry decoder $H^{\mathrm{geo}}$ \\
\midrule
DepthSplat~\cite{depthsplat} & per-pixel Gaussian features after the feature upsampler & 96 & Gaussian head and unprojection of each pixel along its ray \\
TokenGS~\cite{tokengs} & scene latent tokens entering the decoder & 1024 & key/value projection, decoder blocks with the Gaussian query tokens, and output head \\
YoNoSplat~\cite{yonosplat} & per-view features entering the point and Gaussian heads & 2048 & point head and Gaussian head, mapped to world coordinates \\
VolSplat~\cite{volsplat} & sparse voxel features entering the Gaussian head & 164 & sparse Gaussian head and voxel-to-Gaussian mapping \\
AnySplat~\cite{anysplat} & per-pixel features before the last layer of the Gaussian head & 128 & last layer of the Gaussian head and voxel fusion \\
OffTheGrid~\cite{offthegrid} & feature map of the Gaussian decoder backbone & 32 & keypoint detection, descriptor sampling, and Gaussian decoder \\
\bottomrule
\end{tabular*}
\endgroup
\end{table*}

% =====================================================================
\section{Experimental setup}
\label{sec:supp_setup}

\subsection{Separated-view split}
\label{sec:supp_split}

The separated-view split covers 15 DL3DV~\cite{dl3dv}, 9 Mip-NeRF 360~\cite{mipnerf360}, and 8 Tanks and Temples~\cite{tanksandtemples} scenes.
All 15 DL3DV scenes are from the DL3DV test set.
Inputs and novel views are chosen from the dataset cameras and feature matches between source images only; no output of any compared method enters the selection.

\paragraph{Inputs.}
We order the cameras of a scene along the capture trajectory: by capture order for DL3DV, and by the azimuth of the camera centers in their best-fit plane for Mip-NeRF 360 and Tanks and Temples, whose captures circle the scene.
Let $q$ be the point closest to all optical axes in the least-squares sense.
A window of consecutive cameras with end cameras $s$ and $e$ spans the angle
\begin{equation}
    \theta=\angle\bigl(\mathbf o_s-q,\;\mathbf o_e-q\bigr),
    \label{eq:supp_span}
\end{equation}
where $\mathbf o$ denotes a camera center, and we prefer the window whose span is closest to $120^\circ$.
Within the window, every camera has a normalized angular position $u\in[0,1]$, with $u=0$ and $u=1$ at the two end cameras.
The inputs are the cameras nearest to the positions
\begin{equation}
\begin{aligned}
    U_4&=\bigl\{0,\tfrac13,\tfrac23,1\bigr\},\\
    U_6&=U_4\cup\bigl\{\tfrac16,\tfrac56\bigr\},\\
    U_8&=U_6\cup\bigl\{\tfrac49,\tfrac59\bigr\},
\end{aligned}
\label{eq:supp_positions}
\end{equation}
so the input sets are nested, $\mathcal C_4\subset\mathcal C_6\subset\mathcal C_8$, and the 4-input set already covers the whole window.
For connectivity, every two inputs that are adjacent in $u$, at every input count, must share at least 100 keypoint matches that are verified against the dataset poses with a reprojection error of at most 2 pixels, and the matches must fall in at least 4 cells of a $4\times4$ grid in both images.
If a pair fails, the interior positions are shifted by at most $0.1$, trying candidates in order of increasing total shift.

\paragraph{Novel views.}
Novel views are drawn from the cameras outside $\mathcal C_8$.
A candidate $t$ lies between inputs $i$ and $j$ if its center projects onto the middle of their baseline, stays close to it, and its orientation agrees with both:
\begin{equation}
\begin{aligned}
    &\frac{(\mathbf o_t-\mathbf o_i)^{\!\top}(\mathbf o_j-\mathbf o_i)}{\|\mathbf o_j-\mathbf o_i\|^2}\in[0.1,\,0.9],\\[2pt]
    &\frac{\|\mathbf o_t-\mathbf o_i\|+\|\mathbf o_t-\mathbf o_j\|}{\|\mathbf o_j-\mathbf o_i\|}\le1.5,\\[2pt]
    &\angle(\mathbf a_t,\mathbf a_i)\le60^\circ,\quad\angle(\mathbf a_t,\mathbf a_j)\le60^\circ,\\[2pt]
    &d(R_t,R_i)+d(R_t,R_j)-d(R_i,R_j)\le20^\circ,
\end{aligned}
\label{eq:supp_between}
\end{equation}
where $\mathbf a$ is the optical axis, $R$ the camera rotation, and $d$ the rotation angle between two orientations.
For novel-view support, a candidate must additionally observe at least 50 scene points that are triangulated jointly with at least 2 inputs (reprojection error at most 2 pixels, ray angle at least $0.5^\circ$) and that cover at least 6 cells of the $4\times4$ grid.
Input pairs and candidates are visited in a fixed order that is independent of all methods, and the first admissible candidate of a pair is taken.
The 4-input setting receives 3 novel views; the 6- and 8-input settings keep the previous novel views and each add 2, drawn with the pairs and the support test of the larger input set, so that $\mathcal T_4\subset\mathcal T_6\subset\mathcal T_8$ with 3, 5, and 7 views.
Candidates within $0.05$ times the median input spacing and $3^\circ$ of an already selected view are skipped.

\Cref{tab:supp_split} lists the selected frames of all 32 scenes.

\begin{table*}[t]
\centering
\caption{\textbf{Separated-view split.}
Frame numbers (digits of the source file names), zero-padded to a common width within each dataset.
The 4-input setting uses the first group of inputs and novel views; the 6- and 8-input settings each add the next group.
DL3DV scenes are identified by the first 8 characters of their hash.}
\label{tab:supp_split}
\begingroup\footnotesize\setlength{\tabcolsep}{4pt}\renewcommand{\arraystretch}{0.95}
\begin{tabular*}{\linewidth}{@{\extracolsep{\fill}}lrrrrrr@{}}
\toprule
\multirow{2}{*}{Scene} & \multicolumn{3}{c}{Inputs} & \multicolumn{3}{c}{Novel views} \\
\cmidrule(lr){2-4}\cmidrule(lr){5-7}
 & \multicolumn{1}{c}{4 inputs} & \multicolumn{1}{c}{added for 6} & \multicolumn{1}{c}{added for 8} & \multicolumn{1}{c}{4 inputs} & \multicolumn{1}{c}{added for 6} & \multicolumn{1}{c}{added for 8} \\
\midrule
\multicolumn{7}{@{}l}{\emph{DL3DV}} \\
\texttt{032dee9f} & 178, 246, 283, 318 & 224, 300 & 259, 271 & 145, 249, 266 & 059, 303 & 040, 239 \\
\texttt{08539793} & 169, 212, 255, 355 & 194, 280 & 227, 238 & 035, 079, 217 & 060, 103 & 234, 325 \\
\texttt{093ef327} & 237, 251, 263, 282 & 244, 269 & 254, 259 & 092, 117, 250 & 100, 273 & 101, 321 \\
\texttt{0a1b7c20} & 000, 050, 085, 119 & 037, 096 & 061, 072 & 067, 266, 291 & 239, 269 & 249, 253 \\
\texttt{0bfdd020} & 099, 110, 122, 149 & 105, 131 & 114, 118 & 277, 289, 294 & 107, 124 & 119, 279 \\
\texttt{119fd56d} & 148, 155, 163, 171 & 152, 166 & 158, 160 & 149, 159, 169 & 154, 165 & 157, 161 \\
\texttt{12649316} & 077, 093, 110, 127 & 085, 119 & 099, 105 & 088, 252, 270 & 123, 276 & 262, 266 \\
\texttt{14eb48a5} & 182, 212, 225, 243 & 196, 234 & 216, 221 & 039, 150, 227 & 143, 194 & 191, 321 \\
\texttt{15ff83e2} & 242, 258, 276, 287 & 250, 283 & 263, 270 & 014, 159, 256 & 277, 285 & 163, 267 \\
\texttt{165f5af8} & 000, 034, 068, 113 & 022, 082 & 047, 057 & 174, 231, 328 & 039, 091 & 004, 198 \\
\texttt{183dd248} & 272, 292, 314, 332 & 282, 322 & 300, 307 & 286, 296, 329 & 101, 144 & 106, 147 \\
\texttt{1da888bd} & 023, 046, 081, 122 & 034, 104 & 056, 066 & 029, 048, 097 & 225, 227 & 053, 078 \\
\texttt{2991a75d} & 169, 196, 228, 236 & 187, 232 & 213, 224 & 060, 207, 354 & 226, 229 & 235, 329 \\
\texttt{2cbfe286} & 017, 068, 095, 141 & 048, 116 & 078, 086 & 023, 065, 181 & 044, 207 & 071, 097 \\
\texttt{2f3e1c0f} & 118, 135, 151, 190 & 126, 160 & 140, 145 & 035, 045, 132 & 049, 156 & 023, 213 \\
\midrule
\multicolumn{7}{@{}l}{\emph{Mip-NeRF 360}} \\
\emph{bicycle} & 8703, 8797, 8848, 8867 & 8799, 8804 & 8758, 8842 & 8843, 8866, 8868 & 8841, 8846 & 8803, 8806 \\
\emph{bonsai} & 5571, 5610, 5770, 5808 & 5587, 5788 & 5818, 5847 & 5574, 5777, 5820 & 5793, 5798 & 5586, 5845 \\
\emph{counter} & 5944, 5978, 6008, 6041 & 5960, 6027 & 5985, 6001 & 5956, 5967, 6007 & 6006, 6012 & 5977, 6018 \\
\emph{flowers} & 9079, 9089, 9093, 9127 & 9081, 9091 & 9087, 9129 & 9135, 9167, 9173 & 9084, 9125 & 9086, 9133 \\
\emph{garden} & 8012, 8054, 8077, 8136 & 8052, 8104 & 7982, 8018 & 7980, 8020, 8106 & 8016, 8108 & 8053, 8110 \\
\emph{kitchen} & 0797, 0834, 0867, 0905 & 0826, 0853 & 0813, 0845 & 0817, 0820, 0881 & 0890, 0895 & 0843, 0920 \\
\emph{room} & 4686, 4839, 4873, 4905 & 4843, 4884 & 4671, 4832 & 4676, 4682, 4809 & 4684, 4853 & 4668, 4868 \\
\emph{stump} & 9246, 9250, 9266, 9270 & 9227, 9230 & 9228, 9267 & 9264, 9268, 9286 & 9213, 9231 & 9229, 9304 \\
\emph{treehill} & 8932, 8936, 8964, 8993 & 8934, 8941 & 8885, 8910 & 8912, 8939, 8990 & 8937, 8965 & 8935, 8940 \\
\midrule
\multicolumn{7}{@{}l}{\emph{Tanks and Temples}} \\
\emph{Family} & 081, 087, 097, 105 & 016, 102 & 089, 091 & 086, 093, 152 & 101, 144 & 088, 149 \\
\emph{Francis} & 034, 048, 128, 248 & 008, 041 & 029, 133 & 006, 035, 127 & 045, 121 & 024, 130 \\
\emph{Horse} & 034, 046, 098, 145 & 050, 095 & 044, 100 & 101, 137, 140 & 036, 097 & 040, 041 \\
\emph{Lighthouse} & 054, 071, 249, 261 & 235, 255 & 076, 079 & 240, 248, 250 & 056, 072 & 232, 238 \\
\emph{M60} & 026, 154, 188, 207 & 161, 195 & 174, 180 & 039, 170, 196 & 048, 198 & 177, 194 \\
\emph{Panther} & 094, 115, 151, 278 & 102, 282 & 121, 128 & 096, 259, 277 & 113, 140 & 133, 274 \\
\emph{Playground} & 130, 155, 168, 185 & 004, 147 & 162, 303 & 151, 295, 302 & 159, 284 & 132, 161 \\
\emph{Train} & 126, 135, 248, 263 & 132, 148 & 137, 246 & 243, 245, 257 & 147, 235 & 138, 266 \\
\bottomrule
\end{tabular*}
\endgroup
\end{table*}

\subsection{LLFF split}
\label{sec:supp_llff}

On LLFF~\cite{llff} we follow the split of optimization-based sparse-view methods~\cite{regnerf,fsgs}.
With the $M$ images of a scene sorted by file name and indexed from 0, the novel views are
\begin{equation}
    \mathcal T=\{\,n: n\bmod 8=0\,\},
    \label{eq:supp_llff_test}
\end{equation}
and the $K$ inputs are sampled evenly from the remaining images $p_0,\dots,p_{L-1}$:
\begin{equation}
    \mathcal C_K=\Bigl\{\,p_{\operatorname{round}\left(\frac{l\,(L-1)}{K-1}\right)}: l=0,\dots,K-1\Bigr\}.
    \label{eq:supp_llff_train}
\end{equation}
The novel views are therefore the same for 3 and 6 inputs (43 views over the 8 scenes, \cref{tab:supp_llff_split}).
Images are resized to $800\times600$.

\begin{table}[t]
\centering
\caption{\textbf{LLFF split.}
Image indices after sorting by file name, starting from 0, zero-padded to a common width.}
\label{tab:supp_llff_split}
\begingroup\scriptsize\setlength{\tabcolsep}{2.5pt}\renewcommand{\arraystretch}{0.95}
\begin{tabular*}{\linewidth}{@{\extracolsep{\fill}}lrrrr@{}}
\toprule
Scene & \multicolumn{1}{c}{$M$} & \multicolumn{1}{c}{3 inputs} & \multicolumn{1}{c}{6 inputs} & \multicolumn{1}{c}{Novel views} \\
\midrule
\emph{fern} & 20 & 01, 10, 19 & 01, 04, 07, 12, 15, 19 & 00, 08, 16 \\
\emph{flower} & 34 & 01, 17, 33 & 01, 07, 13, 20, 26, 33 & 00, 08, 16, 24, 32 \\
\emph{fortress} & 42 & 01, 21, 41 & 01, 09, 17, 25, 33, 41 & 00, 08, 16, 24, 32, 40 \\
\emph{horns} & 62 & 01, 30, 61 & 01, 13, 25, 37, 49, 61 & 00, 08, 16, 24, 32, 40, 48, 56 \\
\emph{leaves} & 26 & 01, 12, 25 & 01, 05, 10, 15, 20, 25 & 00, 08, 16, 24 \\
\emph{orchids} & 25 & 01, 12, 23 & 01, 05, 10, 14, 19, 23 & 00, 08, 16, 24 \\
\emph{room} & 41 & 01, 20, 39 & 01, 09, 17, 23, 31, 39 & 00, 08, 16, 24, 32, 40 \\
\emph{trex} & 55 & 01, 28, 54 & 01, 11, 22, 33, 44, 54 & 00, 08, 16, 24, 32, 40, 48 \\
\bottomrule
\end{tabular*}
\endgroup
\end{table}

\begin{table*}[t]
\centering
\caption{\textbf{Configurations.}
One configuration per dataset and pretrained model, shared by all scenes and input counts of that combination.
$r$: rank of the geometry adaptation matrices; $\eta$: learning rates of the geometry adaptation matrices ($W$), the geometry compensation decoder ($\psi$), the local embeddings ($v$), the opacity-logit residuals ($\ell$), and the spherical-harmonic residuals of degree 0 ($\mathbf c_0$) and of higher degree ($\mathbf c_{>0}$); $\tau$: splitting threshold (\cref{sec:supp_split_rule}).}
\label{tab:supp_config}
\begingroup\small\setlength{\tabcolsep}{4pt}\renewcommand{\arraystretch}{0.98}
\begin{tabular*}{\linewidth}{@{\extracolsep{\fill}}llcccccccc@{}}
\toprule
Dataset & Model & $r$ & $\eta_W$ & $\eta_\psi$ & $\eta_v$ & $\eta_\ell$ & $\eta_{\mathbf c_0}$ & $\eta_{\mathbf c_{>0}}$ & $\tau$ \\
\midrule
\multirow{5}{*}{DL3DV} & DepthSplat & 64 & 0.001 & 0.01 & 0.04 & 0.025 & 0.01 & 0.001 & $2\times10^{-4}$ \\
 & TokenGS & 64 & 0.002 & 0.01 & 0.02 & 0.025 & 0.01 & 0.001 & $2\times10^{-4}$ \\
 & YoNoSplat & 16 & 0.001 & 0.001 & 0.01 & 0.025 & 0.01 & 0.001 & $2\times10^{-4}$ \\
 & AnySplat & 64 & 0.001 & 0.01 & 0.01 & 0.025 & 0.01 & 0.001 & $4\times10^{-4}$ \\
 & OffTheGrid & 64 & 0.001 & 0.003 & 0.01 & 0.025 & 0.01 & 0.001 & $2\times10^{-4}$ \\
\midrule
\multirow{3}{*}{Mip-NeRF 360} & DepthSplat & 64 & 0.002 & 0.001 & 0.04 & 0.025 & 0.01 & 0.001 & $1\times10^{-4}$ \\
 & TokenGS & 64 & 0.002 & 0.001 & 0.02 & 0.025 & 0.01 & 0.001 & $1\times10^{-4}$ \\
 & YoNoSplat & 64 & $5\times10^{-4}$ & 0.001 & 0.01 & 0.025 & 0.01 & 0.001 & $2\times10^{-4}$ \\
\midrule
\multirow{3}{*}{Tanks and Temples} & DepthSplat & 64 & $5\times10^{-4}$ & 0.01 & 0.04 & 0.025 & 0.01 & 0.001 & $2\times10^{-4}$ \\
 & TokenGS & 64 & 0.002 & 0.01 & 0.01 & 0.025 & 0.01 & 0.001 & $2\times10^{-4}$ \\
 & YoNoSplat & 64 & $5\times10^{-4}$ & 0.001 & 0.01 & 0.025 & 0.01 & 0.001 & $2\times10^{-4}$ \\
\midrule
\multirow{3}{*}{LLFF} & DepthSplat & 64 & 0.001 & 0.01 & 0.02 & 0.025 & 0.01 & 0.001 & $2\times10^{-4}$ \\
 & VolSplat & 64 & 0.001 & 0.01 & 0.03 & 0.025 & 0.01 & 0.001 & $1\times10^{-4}$ \\
 & YoNoSplat & 64 & 0.001 & 0.002 & 0.06 & 0.05 & 0.0025 & $1.25\times10^{-4}$ & $2\times10^{-4}$ \\
\bottomrule
\end{tabular*}
\endgroup
\end{table*}

\begin{table*}[t]
\centering
\caption{\textbf{Per-dataset results: DL3DV.}
Means over 15 scenes and all novel views.
Best/second-best: \best{bold}/\second{underlined}.}
\label{tab:supp_dl3dv}
\resulttable{%
FSGS & \multirow{6}{*}{\centering\shortstack{Sparse-view\\3DGS}} & 16.376 & 0.488 & 0.354 & 19.543 & 0.652 & 0.222 & 21.071 & 0.714 & 0.181 \\
CoR-GS &  & 16.379 & 0.499 & 0.400 & 19.107 & 0.646 & 0.229 & 20.640 & 0.711 & 0.176 \\
D$^2$GS &  & 16.061 & 0.466 & 0.364 & 18.646 & 0.617 & 0.253 & 20.278 & 0.695 & 0.197 \\
DropGaussian &  & 16.252 & 0.473 & 0.358 & 18.618 & 0.619 & 0.253 & 20.552 & 0.703 & 0.187 \\
DNGaussian &  & 15.473 & 0.433 & 0.414 & 17.922 & 0.578 & 0.288 & 19.511 & 0.659 & 0.227 \\
SparseGS &  & 16.207 & 0.467 & 0.331 & 18.485 & 0.600 & 0.236 & 19.792 & 0.664 & 0.196 \\
\midrule
DepthSplat & \multirow{3}{*}{\centering\shortstack{Feed-forward\\prediction}} & 18.021 & 0.645 & 0.227 & 18.666 & 0.679 & 0.212 & 19.325 & 0.698 & 0.201 \\
TokenGS &  & 17.026 & 0.561 & 0.278 & 18.039 & 0.605 & 0.252 & 18.417 & 0.623 & 0.240 \\
YoNoSplat &  & 11.645 & 0.298 & 0.564 & 11.747 & 0.301 & 0.555 & 11.798 & 0.302 & 0.558 \\
\midrule
TokenGS-50 steps & \multirow{2}{*}{\centering\shortstack{Test-time\\training}} & 17.400 & 0.531 & 0.301 & 19.045 & 0.602 & 0.261 & 19.399 & 0.619 & 0.247 \\
TokenGS-1500 steps &  & 16.875 & 0.476 & 0.377 & 19.357 & 0.623 & 0.221 & 20.275 & 0.674 & 0.179 \\
\midrule
DepthSplat & \multirow{3}{*}{\centering\shortstack{Direct\\optimization}} & \second{19.146} & \second{0.659} & \second{0.177} & 20.762 & \second{0.717} & \second{0.147} & 21.519 & \second{0.745} & \second{0.134} \\
TokenGS &  & 18.749 & 0.626 & 0.200 & 20.583 & 0.700 & 0.158 & 21.537 & 0.729 & 0.141 \\
YoNoSplat &  & 16.157 & 0.435 & 0.327 & 17.243 & 0.490 & 0.293 & 17.956 & 0.524 & 0.262 \\
\midrule
DepthSplat & \multirow{3}{*}{PGGS} & \best{19.352} & \best{0.673} & \best{0.170} & \best{21.100} & \best{0.733} & \best{0.139} & \second{21.679} & \best{0.756} & \best{0.128} \\
TokenGS &  & 19.042 & 0.639 & 0.198 & \second{20.916} & 0.710 & 0.154 & \best{21.885} & 0.737 & 0.139 \\
YoNoSplat &  & 17.988 & 0.515 & 0.277 & 19.075 & 0.561 & 0.236 & 19.760 & 0.588 & 0.211 \\
}
\end{table*}

\subsection{Camera-separation definitions}
\label{sec:supp_separation}

Fig.~\ref{fig:cameras} summarizes how far apart the inputs of a scene are with 2 quantities.
For $K$ inputs with camera centers $\mathbf o_k$ and unit optical axes $\mathbf a_k$, the \emph{pairwise optical-axis angle} is the mean angle over all $\binom K2$ input pairs,
\begin{equation}
    \bar\theta=\binom K2^{-1}\sum_{k<l}\arccos\bigl(\mathbf a_k^{\!\top}\mathbf a_l\bigr),
    \label{eq:supp_axis}
\end{equation}
and the \emph{depth-normalized camera distance} divides the mean pairwise distance between camera centers by the mean subject depth,
\begin{equation}
    \bar b=\frac{\binom K2^{-1}\sum_{k<l}\|\mathbf o_k-\mathbf o_l\|}{\frac1K\sum_k d_k}.
    \label{eq:supp_baseline}
\end{equation}
The subject depth $d_k$ of input $k$ is the median camera-space depth of the scene points that project into the central $50\%\times50\%$ window of its image.
Restricting the depth to the central window measures the distance to the captured subject and not to the distant background, and normalizing by it makes $\bar b$ independent of the scene scale.
Each dot in Fig.~\ref{fig:cameras} is one scene, and each bar is the mean over the scenes of a split.

\subsection{Optimization settings and configurations}
\label{sec:supp_config}

All configurations optimize for 1,500 updates with Adam~\cite{adam} ($\beta_1=0.9$, $\beta_2=0.999$), sampling 1 input image per update.
$W_{\downarrow}$ is drawn from a normal distribution with standard deviation $1/\sqrt d$ and $W_{\uparrow}$ starts at zero, so $\Delta z=0$ and PGGS starts exactly from the feed-forward prediction.
The loss weight is $\lambda_{\mathrm p}=0.2$, with LPIPS computed on AlexNet features.

For correction masking (Sec.~\ref{sec:optimization}), each rendering Gaussian is masked independently at every update with a probability that rises linearly from 0 at the first update to $0.2$ at the last.
A masked Gaussian uses zero geometric correction for that update but keeps its splitting offsets and appearance parameters, and masking is disabled at evaluation.

For unposed inputs, each input camera carries a pose residual, consisting of a translation and a rotation in the 6D representation, that is applied to the predicted pose and initialized to the identity.
These residuals are optimized jointly with the scene; intrinsics stay fixed.

\Cref{tab:supp_config} lists the settings that differ between configurations.
Each configuration is fixed per dataset and pretrained model and shared by all scenes and input counts of that combination.

\begin{table*}[t]
\centering
\caption{\textbf{Per-dataset results: Mip-NeRF 360.}
Means over 9 scenes and all novel views.
Best/second-best: \best{bold}/\second{underlined}.}
\label{tab:supp_mip}
\resulttable{%
FSGS & \multirow{6}{*}{\centering\shortstack{Sparse-view\\3DGS}} & 15.546 & 0.402 & 0.505 & 18.373 & 0.531 & 0.390 & 19.871 & 0.600 & 0.340 \\
CoR-GS &  & 15.568 & 0.403 & 0.544 & 18.168 & 0.529 & 0.406 & 19.422 & 0.593 & 0.360 \\
D$^2$GS &  & 15.400 & 0.396 & 0.522 & 18.413 & 0.524 & 0.390 & 19.538 & 0.591 & 0.339 \\
DropGaussian &  & 15.789 & 0.410 & 0.509 & 18.449 & 0.533 & 0.395 & 19.792 & 0.599 & 0.339 \\
DNGaussian &  & 15.155 & 0.378 & 0.588 & 17.703 & 0.497 & 0.454 & 19.419 & 0.569 & 0.388 \\
SparseGS &  & 15.849 & 0.371 & 0.445 & 17.659 & 0.487 & 0.349 & 19.142 & 0.569 & 0.282 \\
\midrule
DepthSplat & \multirow{3}{*}{\centering\shortstack{Feed-forward\\prediction}} & 17.554 & 0.473 & 0.438 & 17.568 & 0.491 & 0.416 & 18.232 & 0.515 & 0.392 \\
TokenGS &  & 16.106 & 0.410 & 0.502 & 16.542 & 0.431 & 0.495 & 16.779 & 0.442 & 0.479 \\
YoNoSplat &  & 18.005 & 0.429 & 0.513 & 18.366 & 0.443 & 0.477 & 18.806 & 0.457 & 0.451 \\
\midrule
TokenGS-50 steps & \multirow{2}{*}{\centering\shortstack{Test-time\\training}} & 16.791 & 0.407 & 0.543 & 18.190 & 0.451 & 0.494 & 18.784 & 0.470 & 0.475 \\
TokenGS-1500 steps &  & 15.564 & 0.363 & 0.539 & 17.075 & 0.394 & 0.483 & 18.299 & 0.433 & 0.439 \\
\midrule
DepthSplat & \multirow{3}{*}{\centering\shortstack{Direct\\optimization}} & 18.132 & \second{0.491} & \second{0.306} & \second{19.512} & \second{0.558} & \best{0.258} & 20.755 & \best{0.610} & \second{0.221} \\
TokenGS &  & 17.016 & 0.449 & 0.361 & 18.465 & 0.511 & 0.311 & 20.056 & 0.552 & 0.261 \\
YoNoSplat &  & 18.158 & 0.450 & 0.358 & 19.343 & 0.508 & 0.300 & 20.576 & 0.554 & 0.254 \\
\midrule
DepthSplat & \multirow{3}{*}{PGGS} & \second{18.508} & \best{0.505} & \best{0.303} & \best{19.759} & \best{0.562} & \best{0.258} & \second{20.841} & \second{0.605} & \best{0.220} \\
TokenGS &  & 17.458 & 0.460 & 0.345 & 18.961 & 0.508 & 0.299 & 20.505 & 0.543 & 0.251 \\
YoNoSplat &  & \best{19.071} & 0.476 & 0.338 & \best{19.759} & 0.495 & \second{0.293} & \best{20.942} & 0.545 & 0.246 \\
}
\end{table*}

\begin{table*}[t]
\centering
\caption{\textbf{Per-dataset results: Tanks and Temples.}
Means over 8 scenes and all novel views.
Best/second-best: \best{bold}/\second{underlined}.}
\label{tab:supp_tnt}
\resulttable{%
FSGS & \multirow{6}{*}{\centering\shortstack{Sparse-view\\3DGS}} & 14.287 & 0.460 & 0.495 & 15.618 & 0.533 & 0.406 & 16.967 & 0.605 & 0.335 \\
CoR-GS &  & 13.874 & 0.484 & 0.551 & 15.206 & 0.544 & 0.430 & 16.697 & 0.611 & 0.329 \\
D$^2$GS &  & 13.887 & 0.462 & 0.509 & 15.133 & 0.530 & 0.435 & 16.581 & 0.599 & 0.344 \\
DropGaussian &  & 14.134 & 0.466 & 0.497 & 15.524 & 0.544 & 0.412 & 16.896 & 0.608 & 0.337 \\
DNGaussian &  & 13.609 & 0.435 & 0.555 & 14.745 & 0.502 & 0.465 & 16.321 & 0.583 & 0.375 \\
SparseGS &  & 13.742 & 0.420 & 0.462 & 15.065 & 0.498 & 0.382 & 16.762 & 0.577 & 0.298 \\
\midrule
DepthSplat & \multirow{3}{*}{\centering\shortstack{Feed-forward\\prediction}} & 15.590 & \second{0.555} & 0.385 & 16.091 & 0.578 & 0.361 & 16.562 & 0.603 & 0.342 \\
TokenGS &  & 14.555 & 0.493 & 0.454 & 15.369 & 0.521 & 0.436 & 15.736 & 0.540 & 0.418 \\
YoNoSplat &  & 14.550 & 0.464 & 0.512 & 14.293 & 0.463 & 0.497 & 14.510 & 0.472 & 0.482 \\
\midrule
TokenGS-50 steps & \multirow{2}{*}{\centering\shortstack{Test-time\\training}} & 15.326 & 0.497 & 0.466 & 16.377 & 0.530 & 0.434 & 17.184 & 0.556 & 0.407 \\
TokenGS-1500 steps &  & 15.438 & 0.475 & 0.491 & 16.001 & 0.490 & 0.470 & 17.338 & 0.543 & 0.396 \\
\midrule
DepthSplat & \multirow{3}{*}{\centering\shortstack{Direct\\optimization}} & 16.241 & \second{0.555} & \second{0.290} & 17.434 & \second{0.608} & \second{0.253} & 18.552 & \second{0.651} & \second{0.223} \\
TokenGS &  & 15.584 & 0.535 & 0.328 & 16.949 & 0.593 & 0.278 & 17.915 & 0.632 & 0.242 \\
YoNoSplat &  & 16.135 & 0.484 & 0.344 & 17.173 & 0.543 & 0.298 & 18.068 & 0.583 & 0.259 \\
\midrule
DepthSplat & \multirow{3}{*}{PGGS} & \second{16.742} & \best{0.580} & \best{0.286} & \best{18.182} & \best{0.626} & \best{0.245} & \best{18.972} & \best{0.656} & \best{0.218} \\
TokenGS &  & 15.921 & 0.552 & 0.322 & 17.321 & 0.596 & 0.271 & 18.290 & 0.622 & 0.239 \\
YoNoSplat &  & \best{16.851} & 0.523 & 0.327 & \second{17.768} & 0.569 & 0.282 & \second{18.689} & 0.596 & 0.246 \\
}
\end{table*}

\subsection{Compared methods}
\label{sec:supp_baselines}

The 6 optimization-based sparse-view 3DGS methods~\cite{fsgs,corgs,ddgs,dropgaussian,dngaussian,sparsegs} run with their released code and objectives; their initial points and offline priors are computed from the selected inputs only.
All methods, including ours, are evaluated on the same novel views at the same image resolution, with black backgrounds.
Direct optimization starts from the same feed-forward prediction as PGGS and uses the same loss (Eq.~\eqref{eq:loss} with $\lambda_{\mathrm p}=0.2$) and the same 1,500 updates, with the adaptive density control of 3DGS~\cite{gaussians3d} as implemented in gsplat~\cite{gsplat}.
TokenGS test-time training follows its official procedure~\cite{tokengs}, which updates the scene tokens through the frozen decoder, on input images of the same resolution as all other methods; 50 steps is its official budget and 1,500 steps matches ours.

\begin{table*}[t]
\centering
\caption{\textbf{Separated-view reconstruction on common novel views.}
Means over 32 scenes on the 3 novel views shared by all input counts.
Best/second-best: \best{bold}/\second{underlined}.}
\label{tab:supp_common}
\resulttable{%
FSGS & \multirow{6}{*}{\centering\shortstack{Sparse-view\\3DGS}} & 15.620 & 0.457 & 0.432 & 18.197 & 0.582 & 0.317 & 19.890 & 0.659 & 0.254 \\
CoR-GS &  & 15.524 & 0.468 & 0.478 & 17.946 & 0.583 & 0.330 & 19.690 & 0.661 & 0.250 \\
D$^2$GS &  & 15.331 & 0.445 & 0.445 & 17.678 & 0.562 & 0.342 & 19.509 & 0.648 & 0.261 \\
DropGaussian &  & 15.592 & 0.454 & 0.435 & 17.758 & 0.570 & 0.335 & 19.714 & 0.655 & 0.255 \\
DNGaussian &  & 14.918 & 0.418 & 0.498 & 17.043 & 0.531 & 0.381 & 18.763 & 0.618 & 0.301 \\
SparseGS &  & 15.490 & 0.428 & 0.396 & 17.459 & 0.538 & 0.305 & 19.187 & 0.621 & 0.236 \\
\midrule
DepthSplat & \multirow{3}{*}{\centering\shortstack{Feed-forward\\prediction}} & 17.282 & 0.574 & 0.326 & 17.682 & 0.596 & 0.306 & 18.513 & 0.625 & 0.282 \\
TokenGS &  & 16.149 & 0.502 & 0.385 & 16.959 & 0.533 & 0.367 & 17.487 & 0.555 & 0.344 \\
YoNoSplat &  & 14.160 & 0.376 & 0.537 & 14.338 & 0.380 & 0.519 & 14.539 & 0.385 & 0.505 \\
\midrule
TokenGS-50 steps & \multirow{2}{*}{\centering\shortstack{Test-time\\training}} & 16.710 & 0.488 & 0.410 & 18.164 & 0.541 & 0.368 & 18.868 & 0.568 & 0.341 \\
TokenGS-1500 steps &  & 16.147 & 0.444 & 0.451 & 17.886 & 0.525 & 0.355 & 19.137 & 0.578 & 0.297 \\
\midrule
DepthSplat & \multirow{3}{*}{\centering\shortstack{Direct\\optimization}} & \second{18.135} & \second{0.585} & \second{0.242} & \second{19.573} & \second{0.642} & \second{0.203} & \second{20.713} & \second{0.688} & \second{0.170} \\
TokenGS &  & 17.470 & 0.554 & 0.278 & 19.083 & 0.615 & 0.232 & 20.359 & 0.659 & 0.193 \\
YoNoSplat &  & 16.714 & 0.451 & 0.340 & 17.778 & 0.502 & 0.299 & 18.779 & 0.544 & 0.255 \\
\midrule
DepthSplat & \multirow{3}{*}{PGGS} & \best{18.462} & \best{0.603} & \best{0.237} & \best{19.946} & \best{0.654} & \best{0.197} & \best{20.930} & \best{0.691} & \best{0.168} \\
TokenGS &  & 17.816 & 0.567 & 0.271 & 19.464 & 0.620 & 0.225 & 20.687 & 0.657 & 0.187 \\
YoNoSplat &  & 18.009 & 0.506 & 0.307 & 18.955 & 0.539 & 0.264 & 19.966 & 0.577 & 0.222 \\
}
\end{table*}

\begin{figure*}[t]
\centering
\includegraphics[width=\linewidth]{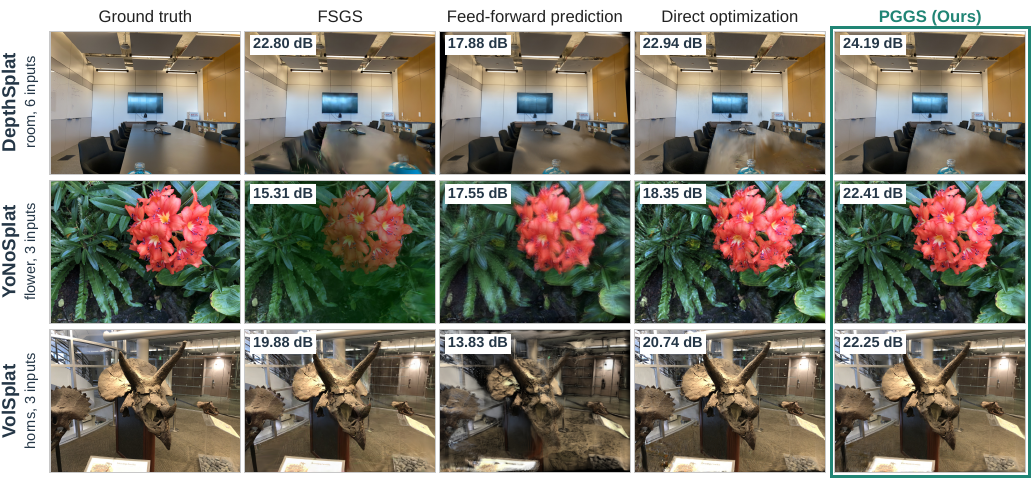}
\caption{\textbf{Novel views on LLFF.}
Selected examples with 3 and 6 inputs; each row uses one pretrained model.
Numbers are full-image PSNR of the shown view.}
\label{fig:supp_llff}
\end{figure*}

\begin{figure*}[t]
\centering
\includegraphics[width=\linewidth]{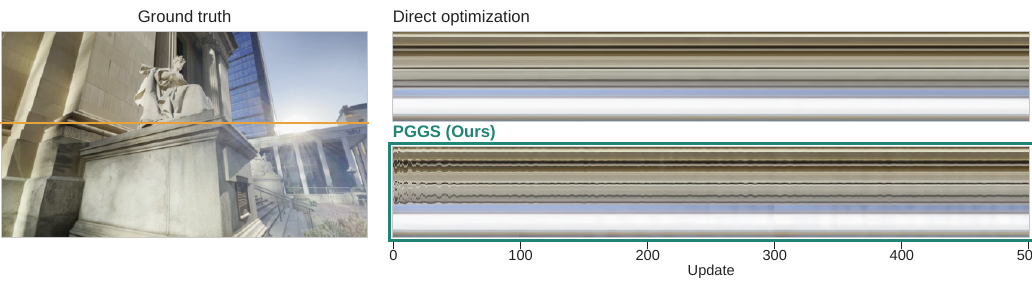}
\caption{\textbf{The scene during the first 500 updates.}
Left: a novel view of a selected DL3DV scene (DepthSplat, 8 inputs); the orange line marks the sliced pixels.
Right: each column of a strip is that line of pixels rendered after one update, from update 0 (left) to update 500 (right).
Both methods start from the same feed-forward prediction.}
\label{fig:supp_motion}
\end{figure*}

\begin{figure*}[t]
\centering
\includegraphics[width=\linewidth]{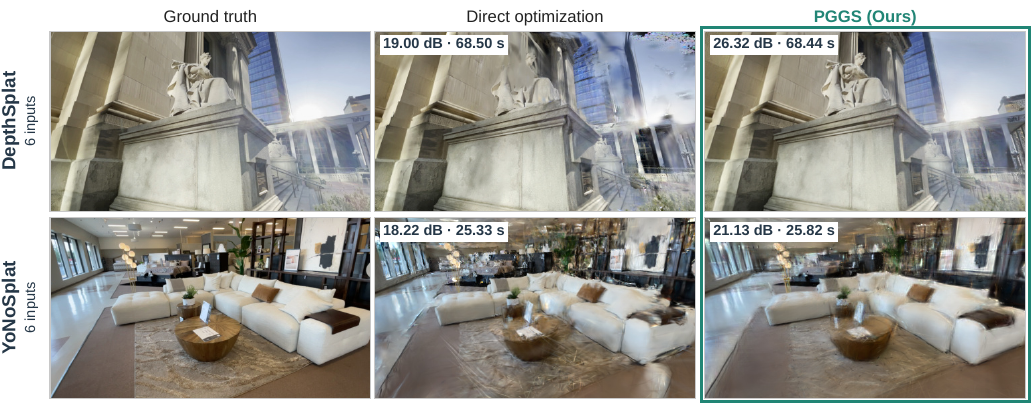}
\caption{\textbf{Direct optimization and PGGS at matched GPU time.}
One novel view of each scene in \cref{tab:supp_time}.
Numbers are the full-image PSNR of the shown view and the GPU time of the scene.}
\label{fig:supp_time}
\end{figure*}

\subsection{Unposed evaluation protocol}
\label{sec:supp_unposed}

AnySplat and OffTheGrid reconstruct the scene in the coordinate frame of their own predicted cameras, and PGGS and direct optimization further refine the input cameras in that frame.
Each novel-view camera is therefore first placed in the frame of the reconstruction, following the evaluation protocol of AnySplat~\cite{anysplat}.
The pretrained model predicts the novel-view camera from the novel image together with the inputs, and the similarity transform that aligns its predicted input cameras with the input cameras of the reconstruction maps this camera into the reconstruction frame.
With the reconstruction frozen, the camera extrinsics are then refined for 100 Adam steps with learning rate $0.005$ to match the novel image, with intrinsics fixed.
Feed-forward prediction, direct optimization, and PGGS follow exactly the same procedure, and each novel view is refined independently.
Metrics are computed at the native resolution of each model, $448\times448$ for AnySplat and $518\times294$ for OffTheGrid on DL3DV, and Tab.~\ref{tab:unposed} compares the 3 conditions within each model.

% =====================================================================
\section{Additional quantitative results}
\label{sec:supp_quant}

\subsection{Per-dataset results}
\label{sec:supp_perdataset}

\Cref{tab:supp_dl3dv,tab:supp_mip,tab:supp_tnt} split Tab.~\ref{tab:separated_views} into its 3 datasets, with the same rows and the same protocol.
Over direct optimization, PGGS raises PSNR in all 27 combinations of dataset, pretrained model, and input count, by up to 1.83\,dB.
Over feed-forward prediction, it raises PSNR in all 27 combinations, by up to 7.96\,dB.
On every dataset and at every input count, the highest PSNR among all 17 rows belongs to a PGGS integration, which leads the best of the 6 sparse-view 3DGS methods by 0.81--3.22\,dB.

\begin{table}[t]
\centering
\caption{\textbf{Matched GPU time.}
2 DL3DV scenes, 6 inputs; means over the 5 novel views of each scene.
Time: GPU time per scene in seconds.}
\label{tab:supp_time}
\begingroup\footnotesize\setlength{\tabcolsep}{2.5pt}\renewcommand{\arraystretch}{0.98}
\begin{tabular*}{\linewidth}{@{\extracolsep{\fill}}llccccc@{}}
\toprule
Model & Method & Time & PSNR$\uparrow$ & SSIM$\uparrow$ & LPIPS$\downarrow$ \\
\midrule
\multirow{2}{*}{DepthSplat} & Direct optimization & 68.5 & 18.140 & 0.665 & 0.214 \\
 & PGGS & 68.4 & \textbf{21.194} & \textbf{0.757} & \textbf{0.114} \\
\midrule
\multirow{2}{*}{YoNoSplat} & Direct optimization & 25.3 & 19.134 & 0.649 & 0.241 \\
 & PGGS & 25.8 & \textbf{21.343} & \textbf{0.716} & \textbf{0.169} \\
\bottomrule
\end{tabular*}
\endgroup
\end{table}

\subsection{Results on common novel views}
\label{sec:supp_common}

In Tab.~\ref{tab:separated_views}, the 4-, 6-, and 8-input settings are evaluated on 3, 5, and 7 novel views.
\Cref{tab:supp_common} reports all 3 settings on the 3 novel views that they share (\cref{sec:supp_split}), so that columns differ only in the inputs; the 4-input columns coincide with Tab.~\ref{tab:separated_views}.
The same ranking holds: PGGS improves PSNR over direct optimization for every model and input count, by 0.22--1.29\,dB, with lower LPIPS throughout, and its strongest integration leads the best sparse-view 3DGS method by 1.04--2.84\,dB.
On these fixed views, additional inputs help PGGS steadily, from 18.46 to 19.95 and 20.93\,dB with DepthSplat.

% =====================================================================
\section{Additional qualitative results on LLFF}
\label{sec:supp_qual}

\Cref{fig:supp_llff} complements Tab.~\ref{tab:llff} with novel views on LLFF, compared against FSGS, the strongest sparse-view 3DGS method on this split.
In \emph{room}, FSGS and direct optimization smear the table and stretch the chairs, while PGGS keeps the table edge and the chair backs in place.
In \emph{flower}, the YoNoSplat prediction is blurred, direct optimization leaves ghosted petals, and FSGS darkens the scene; PGGS recovers the outline of the flower cluster and its individual petals.
In \emph{horns}, the VolSplat prediction is heavily distorted; PGGS restores the overall shape of the skull and keeps the display case behind it more stable than direct optimization.
All panels show the full novel view without cropping.

% =====================================================================
\section{Discussion}
\label{sec:supp_discussion}

\subsection{How the scene changes during optimization}
\label{sec:supp_motion}

For visualization only, we render a fixed novel view after every update, which shows that PGGS and direct optimization reach their results in different ways.
\Cref{fig:supp_motion} condenses the first 500 updates into one image per method: it takes the pixels on one horizontal line of the view, running across the base of the statue and the edge of its pedestal, and places this line after every update side by side.
A structure that stays in place appears as a flat horizontal band, and a structure that moves along the line appears as a band that bends up and down.

With PGGS, scene \emph{geometry} keeps being adjusted.
The bands of the PGGS slice, such as the edge of the pedestal, bend up and down from update to update, most strongly in the early updates, as whole structures are repositioned to fit the inputs.
This follows from the parameterization: an update of the geometry adaptation matrices passes through the frozen decoder and therefore changes all prior primitives decoded from the affected features together, in the way the pretrained model has learned that geometry varies.
The optimization thus keeps adjusting the predicted structures as coherent wholes, using the prior as a geometric model of the scene rather than only as a starting point.

With direct optimization, content mostly \emph{stays in place}.
The bands of its slice stay flat and change only in brightness.
Each Gaussian is an independent parameter that receives only local image gradients, so a misplaced structure rarely travels to where it belongs; instead, the Gaussians that already lie at a given image location change their color, opacity, and shape to reproduce the missing content.
Such a solution reproduces the inputs, but nothing ties it to a consistent surface, and it can break into fragmented edges and floaters once the camera leaves the inputs.

This difference matches the quantitative results: PGGS is geometry-aware during the whole optimization, whereas direct optimization uses the predicted geometry only as a starting point.
It is also consistent with Tab.~\ref{tab:ablation}, where decoding geometry through the frozen decoder adds 0.43--0.53\,dB over optimizing the same prior geometry directly.

\subsection{Direct optimization with matched GPU time}
\label{sec:supp_time}

We compare PGGS with direct optimization under the same GPU time budget on 2 DL3DV scenes with 6 inputs, one with DepthSplat and one with YoNoSplat (\cref{tab:supp_time,fig:supp_time}).
Both methods start from the same feed-forward prediction, use the same inputs and loss, and run on the same GPU for the same time, differing by less than 1\,s per scene; direct optimization keeps its density control.
We evaluate all 5 novel views of each scene.

At the same GPU time, PGGS leads direct optimization by 3.05\,dB and 2.21\,dB in PSNR on the 2 scenes, with clearly better SSIM and LPIPS, and it has the higher PSNR on all 5 novel views of both scenes.
In \cref{fig:supp_time}, direct optimization breaks the facade and the glass wall behind the statue into streaks and fragmented structures and deforms the armrest and the lower edge of the sofa, whereas PGGS keeps these structures coherent.
On these scenes, PGGS turns the same computation into higher novel-view quality.

\end{document}